\pdfoutput=1
\documentclass{article}
\usepackage{jfrExamplee,times}
\usepackage[utf8]{inputenc}
\usepackage[T1]{fontenc}
\usepackage{textcomp}
\usepackage{graphicx}
\usepackage{amsmath,amssymb}
\usepackage{array,booktabs}
\usepackage{apalike}
\usepackage{setspace}
\usepackage[hyphens]{url}

\usepackage{flafter}
\usepackage{placeins}
\usepackage{capt-of}
\makeatletter\def\@listctr{enumiv}\makeatother
\makeatletter
\long\def\@makecaption#1#2{\vskip\abovecaptionskip\noindent #1: #2\par\vskip\belowcaptionskip}
\def\section{\@startsection{section}{1}{\z@}{-2.0ex}{1.5ex}{\Large\bf\raggedright}}
\def\subsection{\@startsection{subsection}{2}{\z@}{-1.8ex}{0.8ex}{\normalsize\bf\raggedright}}
\def\subsubsection{\@startsection{subsubsection}{3}{\z@}{-1.5ex}{0.5ex}{\normalsize\bf\raggedright}}
\makeatother

\title{Embodied Hygiene Inspection: Zero-Shot Mobile Swabbing in Poultry Processing Facilities with Vision-Language Foundation Models}

\author{Chaitanya Pallerla\textsuperscript{1, \textdagger{}}, Shiva Paudel\textsuperscript{1,\textdagger{}}, Dongyi Wang\textsuperscript{1,2,*} \\
\normalfont\normalsize \textsuperscript{1} Department of Biological and Agricultural Engineering, University of Arkansas, Fayetteville, AR 72701, USA \\
\normalfont\normalsize \textsuperscript{2} Department of Food Science, University of Arkansas, Fayetteville, AR 72701, USA \\
\normalfont\normalsize \textsuperscript{\textdagger{}} Equal contribution. \\
\normalfont\normalsize \textsuperscript{*} Correspondence: Dongyi Wang, dongyiw@uark.edu
}

\begin{document}

\maketitle

\begin{abstract}
Environmental swabbing verifies sanitation in poultry processing plants, yet technicians still choose swab sites and collect samples by hand. We present a mobile swabbing robot that maps a pilot-scale poultry processing plant, uses a vision-language model (VLM) to label its surfaces and rate their hygiene risk without task-specific training, and swabs reachable high-risk sites. Because wet stainless steel corrupts depth and equipment moves between visits, map-derived targets can miss by centimeters or meters, so at every stop the VLM corrects the target in the live camera image. In a two-day field test, the day-1 map was reused unchanged at new day-2 spots to test robustness to scene changes. On day 1, map-derived targets lay 83-177 mm (mean 125 mm) from the intended surfaces, and after VLM correction three of four swabs touched them. On day 2, five of eight did (67\% overall, 95\% CI 39-86\%), including a defeathering drum moved about 2 m overnight, which the map-only target missed by 1.6-1.7 m. Over 8 paired spots, the VLM-corrected target lay a median of 13 mm from the contact, against 168 mm for the map-only target (Wilcoxon p = 0.008). On 11 field images, Claude Opus 5.5 chose the high-risk target surface in all cases, compared with 8 for PIVOT and MOKA, 7 for ReKep and 1-3 for VoxPoser. To our knowledge, this is the first study in which a VLM rates hygiene risk and guides contact swabbing by a mobile robot in a poultry plant.
\end{abstract}

\noindent\textbf{Keywords:} hygiene inspection; food safety; mobile swabbing; vision-language models; environmental monitoring
\section{Introduction}

Environmental monitoring is how a food plant verifies the effectiveness of its cleaning and sanitation (FDA, 2017; Tompkin, 2002). Technicians swab selected surfaces and test the samples for indicator organisms or for pathogens such as \textit{Listeria monocytogenes} and \textit{Salmonella}. Guidance sorts the possible sites into four hygienic zones, from Zone 1 surfaces that touch food to Zone 4 areas outside the processing room, but it leaves the choice of the actual surfaces to each plant (FDA, 2017; USDA-FSIS, 2014). In meat and poultry plants, Zone 3 surfaces, drains, defeathering machines and shackles test positive far more often than food-contact surfaces, and some of these sites stay contaminated after routine sanitation (Demaître et al., 2021; Zeng et al., 2021; Zhao et al., 2006).

Robotics has started to automate the swabbing process, but not the decision of where to apply it. In our earlier work, a fixed UR5e arm with a force-sensing swab holder swabbed a 10 \texttimes{} 10 cm test pad per inspection protocol, and its sample recovery outperformed that of trained technicians (Mahmoudi et al., 2025). Tian et al. (2026) then combined this arm with automated swab extraction and an impedance immunosensor for \textit{E. coli} O157:H7. Both studies placed the arm in front of a known surface in the laboratory. Handheld fluorescence imagers can show organic residue on poultry equipment (Lee et al., 2013; Qin et al., 2011), but an inspector still decides where to point them. For a field deployment, a mobile robot in a plant has to do both steps itself. It must decide which surfaces to sample, and it must then place the swab accurately on each chosen surface, which may be a flat table top or a part as narrow as a table leg or a shackle. Sampling guidance asks human samplers to wipe as large an area as practical, for example 30 \texttimes{} 30 cm on a flat surface, and the whole surface of smaller parts (FDA, 2017; USDA-FSIS, 2014), while laboratory protocols, including our earlier work, often use 10 \texttimes{} 10 cm. For a narrow part, an error of a few centimeters may make the robot miss the target completely.

Three properties of a poultry processing hall make these two steps difficult. First, the hall is wet, cold and full of stainless steel (de Medeiros Esper et al., 2021), and light-based sensors return missing or false geometry on reflective surfaces (Labbé \& Michaud, 2019). Depth measurement may therefore fail on exactly the surfaces that matter, and a map built from it is offset from reality. Second, the hall changes from day to day, as carts, bins and even large machines are moved for cleaning, so a map built on one day is partly outdated on the next. Third, many of the sites that sampling guidance flags as high risk are small, overhead (shackle lines), low (drains, leg joints) or inside machines (defeathering drums), and no labeled training data exist for any of them.

Vision-language models (VLMs) address the lack of training data, because they can name equipment they were never fine-tuned on, reason about which surfaces a food-safety guideline would flag, and point at a pixel in an image. Recent manipulation systems use this ability to choose keypoints, either by drawing numbered candidates on the image for the VLM to pick (Liu, Fang, et al., 2024; Nasiriany et al., 2024) or by having a language model write code that composes 3D value maps or constraints (W. Huang et al., 2023; W. Huang et al., 2024). They were evaluated on tabletops with household objects, fixed or hand-pushed arms and objects within arm's reach. The studies trace most failures to the detectors and keypoint proposals that feed the VLM. Oh et al. (2025) brought the same zero-training idea to surface selection for UV disinfection, but still with a fixed arm in a laboratory. None of these systems has been tested in a food processing plant, where targets are seen from several meters away, depth measurement sometimes fails on wet steel and the robot must touch what it selects. Vision-language-action models that output motor commands directly were trained on hundreds of thousands of demonstrations from laboratory and kitchen robots (Kim et al., 2024; Zitkovich et al., 2023). No such demonstrations exist for swabbing in a poultry plant, so we did not consider them for this first deployment.

This paper reports a field deployment of a mobile swabbing robot that uses a VLM at four points in the swabbing loop. The VLM labels the surfaces of a newly built 3D map and rates their hygiene risk, reviews close-up photographs of the candidate sites, corrects the swab target in the live camera image at each stop, and checks the contact image after each touch. The components that move the robot are standard, well-established methods, which are RTAB-Map localization, a navigation stack, inverse kinematics and a force-guarded approach. The robot mapped a pilot-scale poultry processing plant on day 1 and swabbed in it on that day and the next, using the same map. The swab spots on day 2 differed from those on day 1, and the day-1 map was not updated. This cross-day design tests the practical case, where a map is built once and reused while the plant changes around it, and it asks whether the robot can recognize what has changed in the scene and still place the swab accurately.

This study mainly focuses on where to swab and how accurately the swab is placed. It therefore covers mapping and localization in the plant, VLM-based selection of swab sites and correction of the target before contact. The force-guarded contact is a simple guarded motion that we describe and evaluate. The swabs were not assayed, so we report no microbiological results. The main innovation of this work is that a general-purpose VLM, used without any training on plant data, takes the role of the hygiene expert of a mobile robot. It decides which surfaces in a 3D map of the plant carry the highest contamination risk. At each stop, it then corrects in the live camera image where the swab should be placed. In this way, an imperfect and partly outdated map can still guide physical contact. The contributions are fourfold. First, we present a map-to-swab pipeline for a pilot-scale poultry plant in which a VLM labels 3D map segments through Set-of-Marks prompting and rates the hygiene zone and risk of each segment, followed by reachability analysis and zone-quota site selection (Section 3). Second, we introduce VLM target correction at the stop, in which the VLM sees the live image with the planned point of the map drawn on it and chooses the right pixel, and live depth turns that pixel into a 3D target, removing the map-to-reality error before contact (Sections 3.7 and 4.6). Third, we report a two-day field evaluation in which the second day reuses the map of the first, covering navigation of the skid-steer base on a high-friction floor without turning in place, swab contact accuracy, the map-only error that the correction removes and the effect of equipment that moved overnight (Section 4). Fourth, we compare Claude Opus 5.5 offline, on the same 11 field images, with four published VLM point-selection methods, PIVOT (Prompting with Iterative Visual Optimization; Nasiriany et al., 2024), MOKA (Marking Open-world Keypoint Affordances; Liu, Fang, et al., 2024), VoxPoser (composable 3D value maps; W. Huang et al., 2023) and ReKep (Relational Keypoint Constraints; W. Huang et al., 2024), and with a map-only baseline, and we measure their latency, token and compute costs (Section 4.5).

In the following, Section 2 reviews related work, Section 3 describes the system and its methods, Section 4 reports the field experiments and results, Section 5 discusses the limitations of the study and future work, and Section 6 concludes.

\section{Related work}

This section moves from the plant to the software of the robot. Section 2.1 reviews robots built for food processing and food safety applications. Section 2.2 summarizes the manual sampling studies that show where contamination is found, which is the knowledge our VLM is asked to apply. Section 2.3 covers methods that let a VLM choose points in an image, which we use as baselines, and Section 2.4 covers semantic maps and how they cope with change between visits.

\subsection{Robots for food processing and food safety applications}

Robots in meat and poultry plants have so far been built mainly for cutting. De Medeiros Esper et al. (2021) reviewed seven commercial and research systems, from carcass splitters to a chicken-fillet harvester, and every one was a fixed cell on the line. Lyu et al. (2025) reached the same conclusion for livestock, poultry and seafood and noted that most systems run open loop, because force feedback slows the line. The RoBUTCHER cell uses two industrial arms and a cutting-path network trained on carcasses labeled by butchers to remove a pork shoulder autonomously (Mason et al., 2024). Robots in these plants now split, skin, gut and cut carcasses and harvest fillets, but none of them takes the hygiene samples used to verify the effectiveness of cleaning and sanitation.

Hygiene sensing has developed separately from these robots, mostly as handheld tools for inspectors. Lee et al. (2013) built a handheld imager whose violet LEDs excite fluorescence from organic residue and biofilm on equipment and stream the image to a tablet. Qin et al. (2011) excited fluorescence with 400 nm LEDs in a line-scanning hyperspectral imager and used a two-band ratio to separate chicken fat, blood and feces from clean stainless steel in laboratory samples. Both are inspection tools for people working on prepared samples or surfaces they choose. A UR5e arm with a force-sensing sponge holder and a model-based force controller swabbed a 10 \texttimes{} 10 cm tactile pad, and its recovery and coverage were compared with those of trained technicians (Mahmoudi et al., 2025). Tian et al. (2026) added an automated extraction module and an impedance immunosensor, and each part was validated separately on controlled surfaces with inoculated samples. In both studies the swab site was fixed in advance, and the arm never moved through a plant. Our system adds the steps that come before the swab in a real plant, to find the sites with high contamination risk and to reach them.

The closest work on choosing surfaces comes from disinfection robots. Most UV robots follow prior maps and targets set by an operator, and a recent review lists the automatic identification of high-touch surfaces as an open problem (Mehta et al., 2023). Hu et al. (2020) trained a U-Net on real and simulated images to paint high-touch areas onto an RTAB-Map octomap for a mobile manipulator. Qiu et al. (2022) reconstructed high-touch surfaces in 3D in real time on scanned rooms and tested semantic disinfection planning in simulation. Oh et al. (2025) removed the training step by prompting Grounded SAM and a VLM to choose the target surface for a fixed UR10e, using laboratory images of hospital objects. Pierson et al. (2021) ran nightly autonomous patrols of a UVC robot in a food bank warehouse, on a fixed route over a static map. All of these robots irradiate from a distance, so a target that deviates by several centimeters still receives its dose. Instead, in our application, our robot must find that surface in a plant that may change between visits and the swab must touch the chosen surface accurately. Section 5.4 compares the results of these studies with this study.

\subsection{Evidence from manual swabbing studies on where to sample}

Guidance on where to swab is written for human samplers. The FDA (2017) draft guidance defines the four zones and asks that sites be chosen by their potential for contamination. The USDA-FSIS (2014) guideline for ready-to-eat meat and poultry distinguishes food-contact, indirect-contact and non-contact surfaces, treats drains and floors as places to look for harborage, and leaves the list of sites to each plant. Simmons and Wiedmann (2018) asked 16 experts to classify and rate 77 site types and found that drains were the most important site overall (4.06 of 5) and conveyors the most important Zone 2 site. Reviews by Tompkin (2002) and Carpentier and Cerf (2011) explain why some sites matter more, since persistence comes from harborage such as hollow equipment parts, unpolished welds, cracked conveyor belts and gaskets, not from special strains. Both guidance documents also address the area of a sample. The FDA guidance states that the sample size depends on the method used and that, where practical, the area should be as large as possible, for example 30 \texttimes{} 30 cm (1 ft \texttimes{} 1 ft) (FDA, 2017), and the USDA-FSIS guideline asks for a 30 \texttimes{} 30 cm (12 \texttimes{} 12 in) area when possible (USDA-FSIS, 2014). The whole surface is sampled when the part is smaller. The 30 \texttimes{} 30 cm area is thus an example and not a fixed size, and the 10 \texttimes{} 10 cm area used in our earlier laboratory work (Mahmoudi et al., 2025) and in Section 3.6 is a common practical protocol for flat surfaces. Surfaces that are not flat need other sampling techniques. Corners and edges are wiped in several directions with a sponge or swab moistened with neutralizing broth, interior corners, threaded surfaces and screw holes are swabbed or rinsed, small parts such as nuts and gaskets are rinsed, and cracks and crevices are flushed with broth from a pipette (FDA, 2017; USDA-FSIS, 2014).

Some field surveys have shown where the positives actually occur. In three Belgian pork cutting plants, 868 samples taken at sites chosen with plant staff were positive for \textit{L. monocytogenes} in 6\% of Zone 1, 8\% of Zone 2 and 26\% of Zone 3 samples (Demaître et al., 2021). Across 13 Nordic meat, poultry and seafood plants, 66\% of positive environmental samples came from equipment, conveyors and trays and 29\% from floors and drains, and the two poultry plants had the highest prevalence (Gudbjörnsdóttir et al., 2004). Drains are the most persistent of these sites. In a newly built chicken further-processing plant, drains were colonized within the first month of production, and one subtype survived cleaning on eight occasions in four drains over 21 months (Berrang et al., 2010). Drains in a fresh-poultry plant carried 3.6-7.5 log CFU of \textit{Listeria} per 100 cm\textsuperscript{2} that routine sanitation did not reduce (Zhao et al., 2006), and a 2-s hose spray into a contaminated model drain carried \textit{L. innocua} to plates 4 m away (Berrang \& Frank, 2012). In poultry slaughter, \textit{Salmonella} was found on the line after cleaning in all five Belgian plants studied, with the plucking (defeathering) machine the most contaminated machine (17\% positive) and shackles and their wheels the most contaminated transport parts (Zeng et al., 2021). In a Swedish poultry slaughterhouse, plucking fingers and shackles were among the points least well cleaned, judged by aerobic counts, ATP and dipslides (Moazzami et al., 2023).

In all of these studies a person chose the sites and swabbed them by hand. We use this evidence twice, first as the prior knowledge the VLM is asked to apply, and then as the reference for the sites the robot chose (Section 5.1).

\subsection{Vision-language models for choosing points}

Our baselines come from a family of methods that let a VLM answer with a point in the map. Set-of-Mark prompting method segments an image with off-the-shelf models and overlays a numbered mark on each region, so that the VLM can answer with a mark number (Yang et al., 2023). We use the same idea on the segments of our 3D map. PIVOT method draws candidate points or arrows on the image, asks the VLM for the best ones and refits the sampling distribution over several rounds, and it was tested on a mobile manipulator and a Franka arm, with the limitation of fine 3D understanding (Nasiriany et al., 2024). MOKA segments the object with Grounded-SAM, places numbered keypoints on the mask and a grid on the image, and lets GPT-4V choose the grasp, function and target points, which depth then lifts to 3D. It was tested on a fixed Franka with eight tabletop subtasks (Liu, Fang, et al., 2024).

Two other methods utilize the language model to design the entire pipeline. In VoxPoser, a text-only language model calls an open-vocabulary detector, a segmenter and a tracker and composes 3D value maps whose best voxel becomes the goal. It was tested on real tabletop tasks observed by two fixed cameras, and it reports that most errors came from perception (W. Huang et al., 2023). ReKep proposes keypoints from segment masks and DINOv2 features, and GPT-4o writes constraint functions on those keypoints that an optimizer solves. It was tested on seven tasks with fixed or hand-pushed arms, and the study traces the largest share of failures to missing keypoints or the VLM referring to the wrong keypoint (W. Huang et al., 2024). All four baseline methods, PIVOT, MOKA, VoxPoser and ReKep, depend on detectors and segmenters trained on everyday images, such as Segment Anything, OWL-ViT, Grounding DINO and DINOv2 (Kirillov et al., 2023; Liu, Zeng, et al., 2024; Minderer et al., 2022; Oquab et al., 2024). None of them was tested on stainless steel equipment seen from several meters away, which is the setting of our plant. We therefore run all four on the same field images in our experiment (Section 4.5).

Vision-language-action models take a different route and output robot actions directly. RT-2 co-trained a web-scale VLM with robot demonstrations collected by 13 robots over 17 months in an office kitchen (Zitkovich et al., 2023), and OpenVLA trained a 7-billion-parameter model on 970,000 robot episodes and was evaluated on tabletop tasks (Kim et al., 2024). Both take a single image without depth or force, and both need demonstrations from scenes similar to the target, which do not exist for swabbing in a poultry plant. In our system the VLM therefore only chooses targets and judges outcomes, while classical planning and control move the robot.

\subsection{Semantic mapping and dynamic environments}
A map of a food processing facility may need to serve several operating days during which equipment is moved. Among current scene-mapping systems, Kimera is an open-source library for real-time metric-semantic mapping that attaches the labels of a 2D semantic segmentation to a dense stereo point cloud and builds a labeled 3D mesh. Its semantic accuracy dropped most when dense stereo replaced ground-truth depth, because stereo fails on texture-less surfaces such as walls (Rosinol et al., 2020). Hydra organizes such meshes into layered scene graphs of objects, places and rooms, assuming that the building does not change (Hughes et al., 2022). Open-vocabulary maps attach language-aligned features to the geometry. VLMaps fuses pixel features into a top-down grid and names depth noise as a cause of its navigation failures (C. Huang et al., 2023), while ConceptFusion and ConceptGraphs fuse CLIP features and VLM captions into point maps and object graphs of rooms and tabletops (Gu et al., 2024; Jatavallabhula et al., 2023). Once a map is built, planners query it. SayPlan lets a language model search scene graphs of up to 37 rooms (Rana et al., 2023), Clio keeps only the objects relevant to a task and grasped them with a legged robot (Maggio et al., 2024), and OK-Robot picked and dropped objects in real homes (Liu, Orru, et al., 2024). SayPlan and OK-Robot both state that their maps stay fixed after the first scan. All of these systems assume that the depth is correct and treat the map as fixed, two assumptions that fail in a wet poultry hall whose equipment is moved for cleaning. Our system keeps the labeled map for planning but does not rely on it for the final swab target, as explained below.

Methods for dynamic environments follow three approaches. The first removes or updates the parts of a map that no longer match the sensor data, either by deleting outdated laser scans from a pose graph (Walcott-Bryant et al., 2012) or by detecting objects that appear or disappear between visits from free-space evidence (Schmid et al., 2024). The second predicts change, for example periodic patterns learned over weeks of observation (Krajník et al., 2017). The third checks the scene again before acting, either by relocalizing and updating a scene graph locally before each subtask (Yan et al., 2024) or by asking a VLM to compare a reference image with the current one (Obinata et al., 2023). Even so, a survey of long-term autonomy found that most deployed systems still assume a static world (Kunze et al., 2018). These methods were tested in homes, offices and laboratories, where depth is mostly reliable, and the first two rely on depth and free-space cues that fail on wet stainless steel. Our system follows the third approach and makes it less sensitive to depth noise. It uses the map only as a prior for where to go and which surface to swab, and at the stop in front of each swab site the VLM takes the exact target from the live image. Section 4.7 shows the effect of this, because a defeathering drum swabbed on day 2 had been moved from its position in the day-1 map.

\section{Methods}

This section first gives an overview of the system (Section 3.1) and the robot (Section 3.2). It then follows the workflow in the order in which the robot runs it, from mapping and navigation (Section 3.3), surface labeling (Section 3.4), risk rating (Section 3.5) and site selection (Section 3.6) to target correction at the stop (Section 3.7) and contact (Section 3.8).

\subsection{System overview}

As shown in the workflow of Figure 1, the operator first drives the robot once through the hall by joystick while RTAB-Map (Labbé \& Michaud, 2019) builds a 3D map from RGB-D and lidar data. The dense map is then segmented geometrically, each segment is projected into keyframes with a numbered mark, and the VLM names every segment it can see and rates its hygiene zone and risk, after which reachability analysis keeps the surfaces the arm can swab from a feasible base pose and a ranking with a zone quota selects the swab sites. During swabbing, the robot drives to each site using the map. At the stop, the VLM sees the planned point drawn on the live camera image and either keeps it or picks a pixel on the intended surface, which live depth turns into the corrected 3D target. The arm finally moves to a stand-off pose and advances toward the surface until a force threshold is reached, after which the VLM checks the contact image. Mapping and labeling run once per map, whereas correction, contact and verification run at every site on any later day.

\begin{figure}[!htb]
\centering
\includegraphics[width=0.9\linewidth]{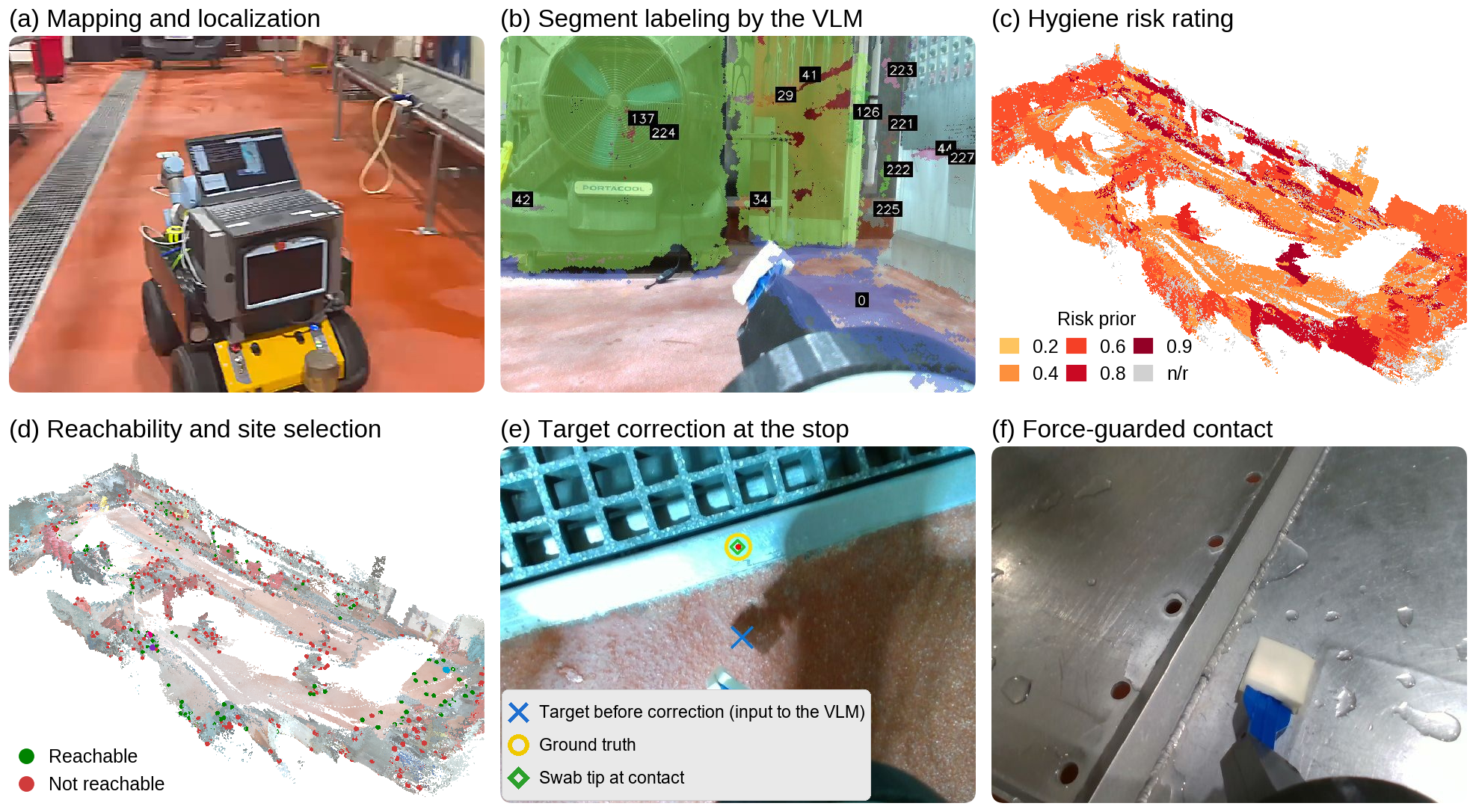}
\caption{Workflow of the system in the poultry processing hall. (a) The robot maps the hall and localizes in the map. (b) The VLM labels the map segments in Set-of-Marks keyframes and (c) rates the hygiene risk of each segment, shown from low (yellow) to high (dark red). (d) Reachable candidate swab points (green) are selected on the high-risk segments. (e) At the stop, Claude Opus 5.5 sees the live wrist-camera image with the target before correction (blue cross) and chooses a pixel on the intended surface, which the operator checks against the sampling literature. This ground truth (yellow circle) is turned into a 3D target with live depth. Here the uncorrected target lay on bare floor, 83 mm from the drain frame, and the green diamond marks where the swab tip touched. (f) The swab is pressed against the surface with a force-guarded approach, and the VLM checks the contact image.}
\label{fig:1}
\end{figure}

The VLM in all four roles was Claude Opus 5.5, used zero-shot without fine-tuning or plant-specific examples. The prompts gave the task, the four sanitation zones used in environmental monitoring of meat and poultry plants and the indicator organisms (Listeria and Salmonella) but no literature excerpts, so risk ratings rely on the model's general knowledge. The chosen sites were then checked against the guidance and field studies of Section 2.2 (Section 4.1). Its four kinds of decision are segment labels and risk, photo review of candidates, target correction and contact verification. Classical path planning and control then carry out these decisions on the robot.

\FloatBarrier
\subsection{Robotics platform}

The robotics platform (Figure 2, Table 1) is a Clearpath Husky A200 skid-steer base carrying a Universal Robots UR5e arm with an OnRobot RG2-FT gripper that holds a sponge swab stick whose tip sits 23 cm from the tool flange of the arm. An Intel RealSense D435i RGB-D camera is mounted on the arm's wrist, and a Hokuyo UST-10LX 2D lidar at the front of the base provides obstacle data and lidar odometry. A laptop with an NVIDIA Quadro T1000 (4 GB) GPU runs ROS Noetic (Open Robotics, 2020), a release of the Robot Operating System (ROS; Quigley et al., 2009), and acts as the ROS master. Because the camera moves with the arm, in the travel pose it looks forward from about 0.85 m above the floor, and the arm can tilt it down onto a table or up toward the shackle line.

\begin{figure}[!htb]
\centering
\includegraphics[width=\linewidth]{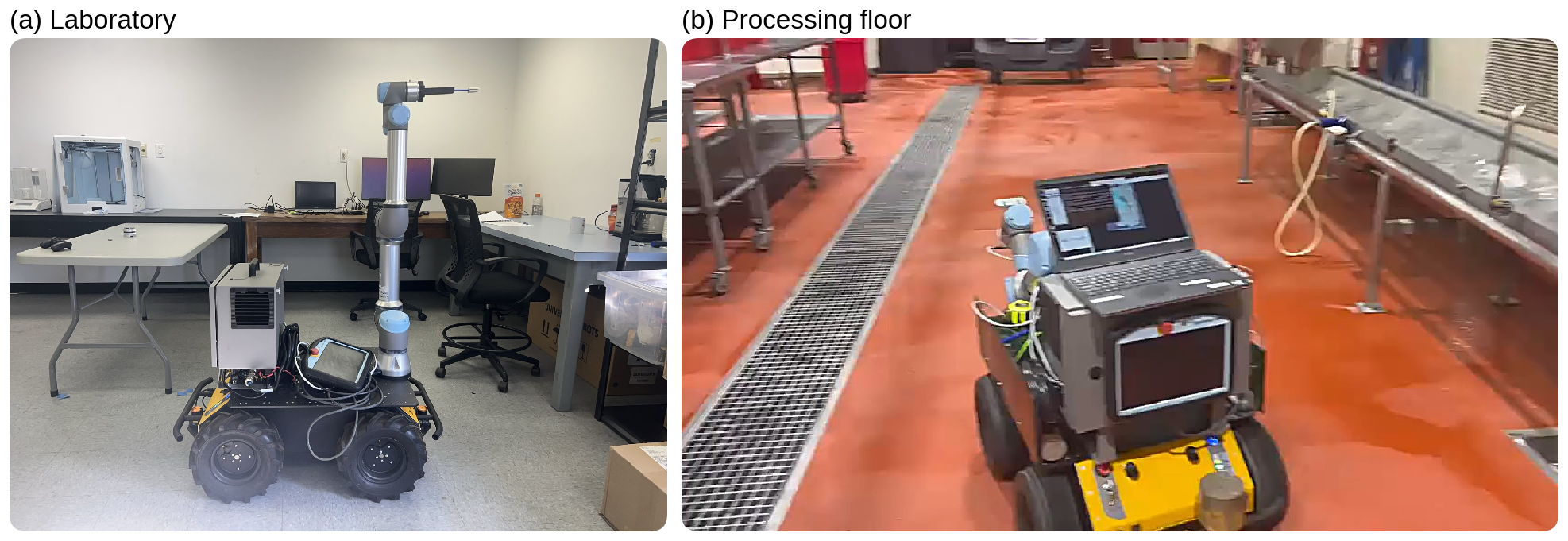}
\caption{The mobile manipulator (a) in the laboratory and (b) on the processing floor. A Clearpath Husky A200 carries a UR5e arm with an RG2-FT gripper holding a sponge swab, a wrist-mounted RGB-D camera and a front 2D lidar.}
\label{fig:2}
\end{figure}

\begin{table}[!htb]
\centering
\caption{Platform and software.}
\label{tab:1}
\footnotesize
\setlength{\tabcolsep}{4pt}
\begin{tabular}{>{\raggedright\arraybackslash}p{0.257\linewidth}>{\raggedright\arraybackslash}p{0.699\linewidth}}
\toprule
\textbf{Component} & \textbf{Specification} \\
\midrule
Mobile base & Clearpath Husky A200, skid-steer, speed capped at 0.3 m/s in this study \\
Arm and end effector & Universal Robots UR5e; OnRobot RG2-FT gripper holding a sponge swab stick; swab tip 23 cm from the tool flange \\
Sensors & Intel RealSense D435i RGB-D camera on the wrist-2 link of the arm; front Hokuyo UST-10LX 2D lidar; Husky wheel encoders and UM7 inertial measurement unit; UR5e joint encoders and built-in force/torque sensor at the tool flange \\
Computer & Laptop with NVIDIA Quadro T1000 (4 GB), ROS Noetic, laptop as ROS master \\
Mapping and localization & RTAB-Map (RGB-D + lidar), occupancy grid at 5 cm \\
Navigation & move\_base with a forward-only DWA local planner and a turn-radius guard node (Section 4.3) \\
VLM & Claude Opus 5.5 (Anthropic), zero-shot, via Claude Code; one fresh call per decision on day 2 \\
Baseline vision models (offline) & Grounding-DINO (tiny), OWL-ViT (B/32), SAM (ViT-B), DINOv2 (ViT-S/14), run on the laptop CPU \\
\bottomrule
\end{tabular}
\end{table}

\FloatBarrier
\subsection{Mapping, localization and navigation in a wet processing hall}

On day 1, the operator drove one loop through the hall by joystick while RTAB-Map built a new database from RGB-D images, lidar and wheel odometry (Figure 3). On day 2, the robot localized in the day-1 map without any update to the map. To find what had changed between the two days, the day-2 travel-camera views were matched to the day-1 map stop by stop, with a small x, y and yaw search to compensate for localization error. Within the views that aligned, an automatic comparison flagged two kinds of change. First, a surface was flagged as new when it stood on floor cells that the map had recorded as free on day 1 and its live points were more than 12 cm from any map point. Second, a map surface was flagged as gone when the live depth behind it now reached more than 15 cm farther. Floors and views beyond 3 m were too noisy for a reliable decision, so every flagged change was also checked visually in the camera images, and only confirmed changes are reported. Figure 11 shows a confirmed new surface, a drum standing where the day-1 map had recorded free floor.

\begin{figure}[!htb]
\centering
\includegraphics[width=\linewidth]{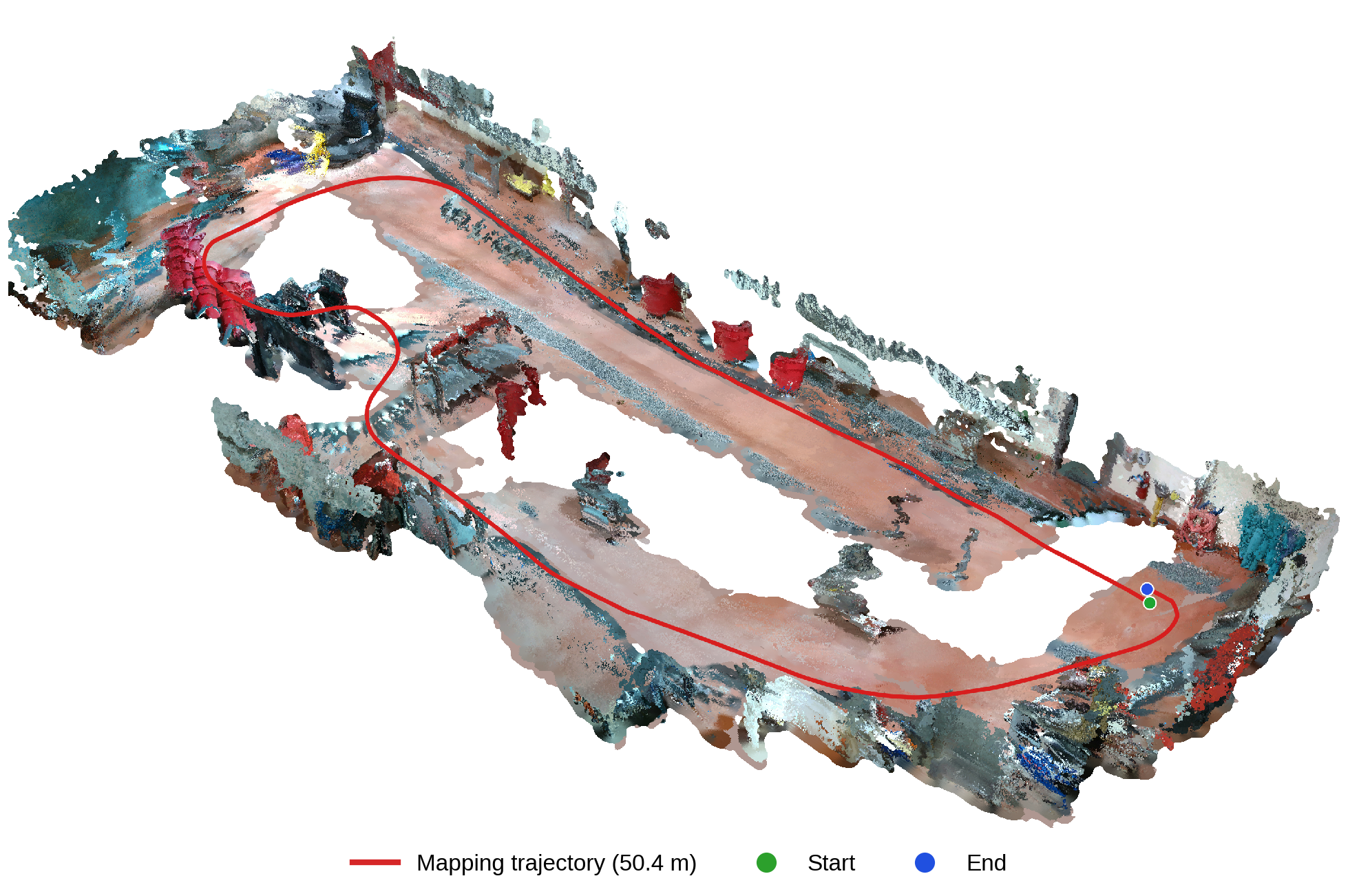}
\caption{The day-1 map of the processing hall seen from the north-west, rendered from the cleaned dense point cloud (11.3 million points), with the 50.4 m joystick mapping drive (start green, end blue).}
\label{fig:3}
\end{figure}

For navigation, waypoints were placed automatically every 2.5 m along the mapping route, so that every turn the robot was asked to make was one it had already made under joystick control. A navigation goal fixed only the position of the base and not its final heading, because the arm can reach targets in front of the robot and on both sides.

The obstacle layer of the costmap, the 2D grid of obstacle costs used by the navigation planner, needed four corrections, which were identified during tests on the robot. First, the depth camera observed part of the robot's own arm about 30 cm ahead of the bumper and marked it as an obstacle, which caused most of the early planner failures, so points on the arm are removed before the obstacle layer is updated. Second, overhead shackle tips and the sloped floor seen by the camera blocked open aisles, so the camera layer was limited to 0.25-1.0 m height and 2.5 m range. Third, lidar returns from the rising floor also blocked aisles, so lidar marking was limited to 2 m. Fourth, the swab protrudes 20 cm beyond the bumper and was added to the robot footprint.

\FloatBarrier
\subsection{Surface segmentation and Set-of-Marks labeling}

After the dense cloud was downsampled to 2 cm and segmented geometrically, a RANSAC plane fit (Fischler \& Bolles, 1981) found the floor, with a local ground height on a 25 cm grid because plant floors slope toward drains. Horizontal and vertical surfaces were grouped by normal direction and density-based clustering, a plane fit decided plane versus object for each cluster, and the remaining points formed object clusters, giving 338 segments in total (Figure 4).

\begin{figure}[!htb]
\centering
\includegraphics[width=\linewidth]{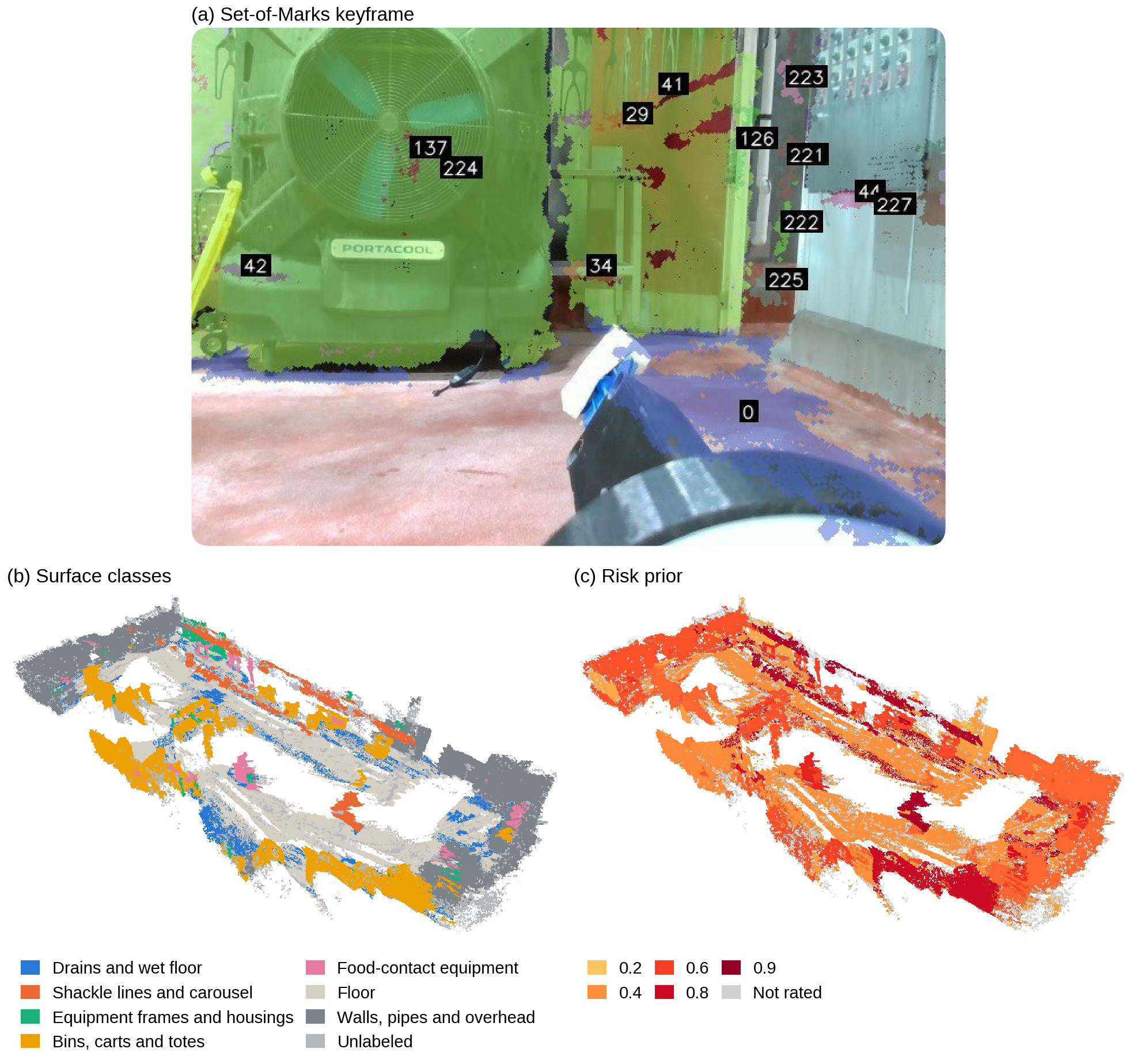}
\caption{(a) One of the 39 Set-of-Marks keyframes, where each map segment is painted in its color and marked with its number, and the VLM names segments by number. (b) The VLM's classification on the map, grouped by color, with drains blue, shackle lines orange, bins and carts yellow, food-contact equipment pink, walls gray. (c) The risk prior per segment, from yellow (low) to dark red (high).}
\label{fig:4}
\end{figure}

Formally, let $p_{i}=(x_{i},y_{i},z_{i})$ be a point of the downsampled cloud, with height $z_{i}$. A plane $\pi =(n,d)$ with unit normal $n$ and offset $d$ contains the points $p$ with $n^{\top}p+d=0$, and the floor plane $\pi^{*}$ is the RANSAC plane with the most points within 3 cm of it,
\begin{equation}
\pi^{*}=\operatorname*{arg\,max}_{\pi }\lvert \{p_{i}:\lvert n^{\top }p_{i}+d\rvert <0.03\,\mathrm{m}\}\rvert 
\label{eq:1}
\end{equation}
The height $h_{i}$ of point $p_{i}$ above the local floor is measured from the ground height $g(c_{i})$ of the 25 cm grid cell $c_{i}$ that contains the point, where $g(c)$ is the 30th percentile $P_{30}$ of the heights $z_{j}$ of the upward-facing points $p_{j}$ in cell $c$, that is, points whose estimated unit normal has a vertical component $\lvert n_{z,j}\rvert >0.85$,
\begin{equation}
h_{i}=z_{i}-g(c_{i}),\quad g(c)=P_{30}\{z_{j}:p_{j}\in c,\lvert n_{z,j}\rvert >0.85\}
\label{eq:2}
\end{equation}
Finally, let $\lambda_{1}\le \lambda_{2}\le \lambda_{3}$ be the eigenvalues of the covariance matrix of the points of a cluster. The cluster is kept as a plane when its thickness $\rho$, the standard deviation of its points along the direction of least spread, satisfies
\begin{equation}
\rho =\sqrt{\lambda_{1}}<\rho_{\max }
\label{eq:3}
\end{equation}
where the threshold $\rho_{\max }$ is 2.5 cm for horizontal and 3 cm for vertical surfaces.

A VLM cannot point reliably at 3D segments, so we used Set-of-Marks prompting (Yang et al., 2023). This method draws each region of the image with a printed number, so that the VLM refers to a region by reading its number instead of estimating pixel coordinates, which Yang et al. (2023) showed to be more reliable. Keyframes were taken about every 1.2 m along the mapping route, giving 39 images. Every segment was projected into each keyframe with the camera pose and intrinsics. Map points occluded in the keyframe, that is, lying behind a nearer surface in its depth image, were removed, the visible pixels were painted in the segment's color, and its numeric identifier was written at its center (Figure 4a). The VLM looked at these 39 annotated images together with a table of segment geometry (height, size and normal). For every segment it could identify, it returned a class (for example floor drain, shackle line, stainless table, cart), a hygiene zone (1-4), whether the surface touches food, a risk prior between 0 and 1, a short list of risk factors and the keyframes it used. It labeled 242 of the 338 segments, while the other 96 were too small or too unclear in the keyframes and received a geometry-based default (Section 3.5).

\FloatBarrier
\subsection{Hygiene risk prior}

The VLM was asked ``How likely is a \textit{Listeria} or \textit{Salmonella} indicator to be found on this surface, or how useful is this site for diagnosis, ignoring whether the robot can reach it?'' No data from this plant was given. The answer therefore reflects only what is visible in the images and the VLM's general knowledge of environmental monitoring practice, including the four-zone convention, and the harborage sites that guidance names (USDA-FSIS, 2014; FDA, 2017). The risk factors the VLM listed are exactly these features as it saw them (Table 2). The 96 unlabelled segments received a fixed default by geometry (floor 0.40, gray floor patch 0.45, low residue 0.35, overhead 0.30, all other segments 0.35).

\begin{table}[!htb]
\centering
\caption{Risk prior by class, as rated by the VLM on the day-1 map (242 labeled segments; selected classes).}
\label{tab:2}
\footnotesize
\setlength{\tabcolsep}{4pt}
\begin{tabular}{>{\raggedright\arraybackslash}p{0.242\linewidth}>{\raggedright\arraybackslash}p{0.102\linewidth}>{\raggedright\arraybackslash}p{0.186\linewidth}>{\raggedright\arraybackslash}p{0.390\linewidth}}
\toprule
\textbf{Class (as labeled)} & \textbf{Segments} & \textbf{Risk prior, median (range)} & \textbf{Risk factors most often given} \\
\midrule
Shackle carousel / shackle line & 2 / 31 & 0.90 / 0.86 (0.68-0.90) & direct carcass contact; drip onto product; difficult to clean \\
Floor drain & 14 & 0.84 (0.68-0.88) & grate-to-floor junction; continuous water flow; biofilm under the grate \\
Evisceration trough & 5 & 0.72 (0.65-0.85) & product contact; water and offal; weld seams \\
Stainless table & 12 & 0.70 (0.60-0.78) & welds and corners; product contact; drip zone \\
Hand-wash sink & 6 & 0.65 (0.60-0.72) & wet; hand contact; drain below \\
Equipment frame / legs & 29 & 0.58 (0.48-0.62) & leg-to-floor junction harborage \\
Wet floor area & 13 & 0.55 (0.48-0.65) & standing water; pallet-jack traffic \\
Cart & 24 & 0.55 (0.48-0.62) & wheels carry contamination between areas \\
Floor (labeled) & 16 & 0.48 (0.42-0.50) & under containers or equipment; drip from the carousel \\
Pipe & 10 & 0.35 (0.28-0.62) & condensation; drain line \\
Electrical box & 6 & 0.30 (0.20-0.30) & touched by workers \\
\bottomrule
\end{tabular}
\end{table}

The planner then raises the prior by fixed amounts from map geometry, capped at 1.0. It adds +0.05 if a water source (drain or wet area) lies within 1 m; +0.05 for a frame, cart, bin or fan point less than 0.35 m above the floor (a junction niche); and +0.04 for a Zone 2-4 point within 1 m of a Zone 1 surface (a transfer path). The resulting score ranks sites the way the guidance would, but it is not a calibrated probability of contamination.

\FloatBarrier
\subsection{Candidate swab sites, reachability and selection}

Candidate swab points were generated only for labeled segments eligible for sampling, that is, segments with a risk prior of at least 0.45 that were not walls, overhead structure, pipes or electrical boxes and that contained at least 30 map points. Each segment received two, four or six candidates depending on its size (fewer than 400, fewer than 3,000, or more map points). Because a 10 \texttimes{} 10 cm swab patch needs a flat area, up to 400 points of the segment were drawn at random and each was tested for local flatness. A plane was fitted to all map points within 6 cm of the point by principal component analysis of their covariance, and the point was kept as flat when the root-mean-square distance of these neighbors from the plane was below 12 mm (20 mm for drain grates, whose slots make the surface rough). Farthest-point sampling then chose the candidates among the flat points so that they spread over the segment (Figure 5a). The swab direction at each candidate is the surface normal estimated from up to 40 neighbors within 8 cm, flipped toward the side of the surface that faced the mapping route, since that is the side the camera observed. Floors and drains were given a vertical normal, and any nearly horizontal surface is swabbed from above.

\begin{figure}[!htb]
\centering
\includegraphics[width=\linewidth]{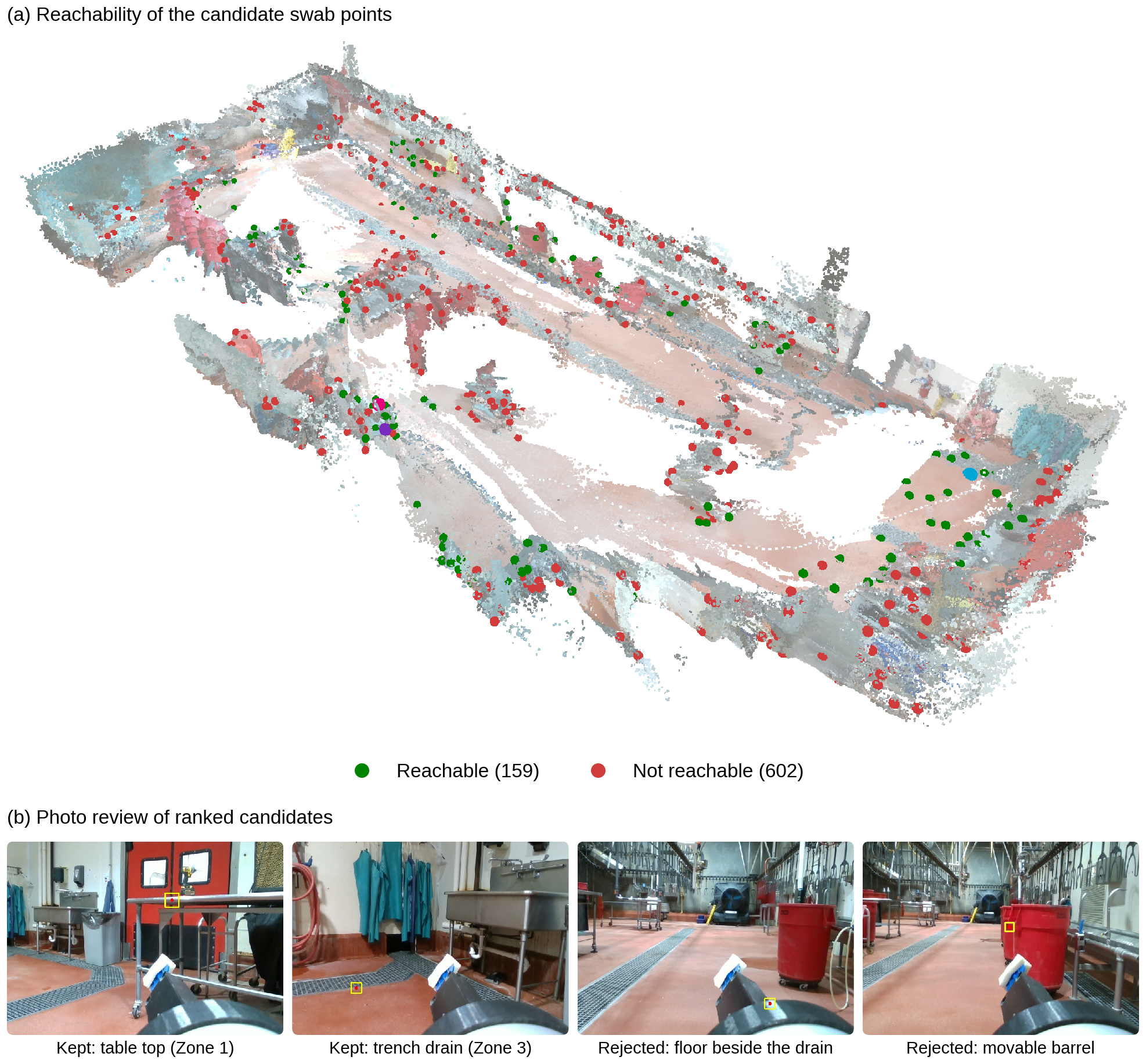}
\caption{(a) Reachability of the 761 candidates, either reachable with the 23 cm swab (green, 159) or not reachable (red, 602). (b) Examples from the photo review, in which the VLM inspected the best depth-confirmed close-up of the top candidates in each zone, with the target boxed. Two kept picks and two of the four rejected picks are shown.}
\label{fig:5}
\end{figure}

Formally, the eligible segments and the number of candidates per segment are
\begin{gather}
\mathcal{S}=\{s:r_{s}\ge 0.45,\kappa_{s}\notin \mathcal{X},N_{s}\ge 30\}\label{eq:4}\\
k_{s}=2+2[N_{s}\ge 400]+2[N_{s}\ge 3000]\label{eq:5}
\end{gather}
where $\mathcal{S}$ is the set of eligible segments, $r_{s}$ is the risk prior, $\kappa_{s}$ the class label and $N_{s}$ the number of map points of segment $s$, $\mathcal{X}$ is the set of excluded classes (walls, overhead structure, pipes and electrical boxes), $k_{s}$ is the number of candidates generated on segment $s$, and $[\cdot]$ equals 1 when its condition holds and 0 otherwise. A sampled point $p$ is flat when
\begin{equation}
\rho (p)=\sqrt{\lambda_{\min }(\Sigma_{p})}<\tau
\label{eq:6}
\end{equation}
where $\Sigma_{p}$ is the covariance matrix of the map points within 6 cm of $p$ and $\lambda_{\min}(\Sigma_{p})$ its smallest eigenvalue, so that $\rho(p)$ is the root-mean-square distance of these points from their fitted plane, and the threshold $\tau$ is 12 mm (20 mm for drain grates).

Each candidate was then tested for reachability with a kinematic model of the robot read from its URDF, with the swab tip 23 cm beyond the tool flange. Base positions were sampled on four rings around the candidate, at radii of 0.45, 0.60, 0.75 and 0.90 m with 24 angles per ring, and a position was kept only if it lay on a traversable cell of the 5 cm occupancy grid. At each kept position, five base headings spaced 30\textdegree{} apart were tried around the heading that places the target in front of the arm, and the base height followed the local floor height. A base pose was discarded when the distance from the arm shoulder to the required tool-flange position exceeded the nominal UR5e reach of 0.85 m less a 3 cm margin, or was shorter than 0.25 m. The ten remaining poses whose shoulder distance was closest to 0.55 m, near the middle of the arm workspace, were tested in that order. For each, damped least-squares inverse kinematics was solved from seven seed configurations for the swab tip, constraining its position and the tool axis, which must point into the surface along the negative normal, while rotation about the swab axis was left free. A solution was accepted when the position error was below 2 mm and the axis error below about 1\textdegree{}. The arm in that configuration was modeled as capsules of 5.5 cm radius along its links and was rejected if any point along the links came closer to the map cloud than this radius, ignoring map points within 20 cm of the contact, where touching is intended. Finally, inverse kinematics was solved again, starting from the accepted solution, for the four corners of the 10 \texttimes{} 10 cm patch centered on the candidate. Each accepted pose received a reachability score $S(q)$, given in Equation (\ref{eq:7}), equal to the product of the manipulability, computed as the ratio of the smallest to the largest singular value of the positional Jacobian, the clearance, computed as the smallest distance between the arm and the map divided by 0.15 m and capped at 1, and the fraction of the patch corners that could be reached. A candidate counted as reachable when at least three of the four corners could be reached, and it kept the base pose with the highest score (Figure 5a). This test checks only that the arm can reach a 10 \texttimes{} 10 cm square around the point. A part narrower than this square, such as a table leg, cannot hold it, and human samplers then wipe along the length of the part instead (Section 2.2), so the swab path of the robot would be adapted in the same way. When no pose passed, the reason was logged as no drivable base pose within reach, no inverse kinematics solution, or a collision.

Formally, the reachability score of an accepted pose with joint configuration $q$ is
\begin{equation}
S(q)=\frac{\sigma_{\min }(J_{p}(q))}{\sigma_{\max }(J_{p}(q))}\cdot \min\Bigl(1,\frac{\delta}{0.15\,\mathrm{m}}\Bigr)\cdot \frac{m}{4}
\label{eq:7}
\end{equation}
where $q$ is the joint configuration of the arm, $J_{p}(q)$ the positional Jacobian of the swab tip, $\sigma_{\min}$ and $\sigma_{\max}$ its smallest and largest singular values, $\delta$ the clearance, that is, the smallest distance between the arm and the map, and $m$ the number of reachable patch corners (out of four).

Reachable candidates were ranked by a utility
\begin{equation}
U(c)={r(c)}^{2}\cdot f(c)\cdot n(c)\cdot t(c)
\label{eq:8}
\end{equation}
where $c$ is a candidate, $r(c)$ its adjusted risk prior (Section 3.5) and $f(c)$ the reachability score $S(q)$ of its best base pose, floored at 0.05. The term $n(c)$ rewards the distance $d$ from $c$ to the spots already chosen, and $t(c)$ penalizes the A* path length $\ell$ from the current robot position to the base pose of the candidate, computed on the 8-connected traversable grid,
\begin{gather}
n(c)=1-\exp\Bigl(-\frac{d^{2}}{2\sigma_{d}^{2}}\Bigr)\label{eq:9}\\
t(c)=\exp\Bigl(-\frac{\ell}{L}\Bigr)\label{eq:10}
\end{gather}
with the length scales $\sigma_{d}=1.5$ m and $L=25$ m. The risk is squared so that it outweighs the other terms. The final pick follows a zone quota typical of environmental monitoring plans (1 \texttimes{} Zone 1, 1 \texttimes{} Zone 2 and 2 \texttimes{} Zone 3 per run) and a seeded random draw. For each pick, the eight candidates with the highest utility in a zone that still needs a sample form the pool, and one of them is drawn with probability proportional to $\exp\bigl[(U-U_{\max})/(0.08\,U_{\max})\bigr]$, where $U_{\max }$ is the highest utility in the pool, so the best site is usually chosen, lower-ranked sites are still sampled occasionally, and the fixed seed keeps the plan reproducible. Two filtering rules removed candidates whose surface normal pointed down (the underside of a lip) and table or platform tops that were not close to horizontal ($\lvert n_{z}\rvert <0.9$, where $n_{z}$ is the vertical component of the unit surface normal), where the plane fit was unreliable. Finally, the VLM reviewed the best depth-confirmed close-up photograph of the top candidates in each zone and could reject a pick (Figure 5b).

\FloatBarrier
\subsection{VLM-based target correction at the stop}

The map-derived target deviates by several centimeters even when the map is accurate, because depth could be missing or noisy on wet stainless steel; localization could add a few centimeters of pose error, and the segment point chosen in the map may sit on a neighboring surface after the segment boundaries are drawn. Before any contact, therefore, the target is corrected from the live camera image. With the arm in its travel pose or in a look pose (looking down onto a table, up toward a shackle, or into a drum), the robot first captures a live RGB-D image, projects the planned target of the map into it with the current camera pose, draws the target as a box and overlays a pixel grid that helps the VLM give coordinates (Figure 1, step 3). The VLM then receives the image, the target description (for example ``the stainless trench drain grate in front of the sink'') and the instruction that the robot will press a swab against it, and it returns either ``keep'' or a pixel $(u,v)$ on the intended surface together with a short reason, for example ``the planned point is on bare floor; the drain frame is 3 cm to the left''. To lift this pixel to 3D, the depth $z$ at the chosen pixel is taken as the median of the valid depths in a 7 \texttimes{} 7 pixel window, and the corrected target in the robot base frame is
\begin{equation}
p_{\mathrm{B}}=R_{\mathrm{BC}}zK^{-1}{[u,v,1]}^{\top}+t_{\mathrm{BC}}
\label{eq:11}
\end{equation}
where $K$ is the camera intrinsic matrix and $(R_{\mathrm{BC}},t_{\mathrm{BC}})$ is the camera pose computed by forward kinematics with the camera on the wrist-2 link. When the first view is far from the target, the arm first moves to a stand-off pose 10-20 cm from the surface, and the image capture, decision and lifting are repeated on the close-up image.

The magnitude of the correction,
\begin{equation}
e=\| p_{\mathrm{B}}-p_{\mathrm{map}}\|
\label{eq:12}
\end{equation}
where $p_{\mathrm{map}}$ is the planned target from the map expressed in the robot base frame, is the map-to-reality error that the VLM removed. The approach direction is the surface normal from the map, and the corrected target is accepted only if the pre-touch pose passes inverse kinematics and collision checks against both the robot body and the live depth cloud. Further rules from the operator require that the arm works only in front of and beside the robot, the target must be at least 12 cm outside the robot footprint, and joint commands are unwrapped so that no wrist turns a full revolution.

\subsection{Force-guarded contact, verification and human oversight}

From a pre-touch pose 10 cm from the corrected target along the surface normal, the arm advances toward the surface in 5 mm steps. It stops when the measured force reaches 5 N or when the tip is 4 cm past the expected surface, whichever comes first. The wrist camera then takes a contact image, and the VLM returns a verdict (on target, off target or unclear) with a reason. The arm retracts along the normal to the pre-touch pose and then to its travel pose.

The deployment used supervised autonomy, in which the robot drove itself between waypoints, and the VLM made every labeling, correction and verification decision. A human operator approved each arm motion and each non-standard base maneuver before it ran, could stop the robot at any time, and took over by joystick when the planner could not find a forward path. Every takeover was counted as an intervention (Section 4.3). The approval step was a safety measure for a first deployment beside processing equipment; it did not change the VLM's decisions.

\FloatBarrier
\section{Experiments and results}

This section first describes the field site and protocol (Section 4.1). The results then follow the workflow, from mapping and site selection (Section 4.2) and navigation (Section 4.3) to swabbing (Section 4.4). The last three subsections compare Claude Opus 5.5 with the baselines (Section 4.5), measure how much the VLM correction gains over the map target (Section 4.6) and examine the changes between the two days (Section 4.7).

\subsection{Field site and protocol}

The experiments took place in the processing hall of the University of Arkansas Pilot Processing Plant on two consecutive days, after normal sanitation. The hall contains an evisceration line with troughs, stainless tables, hand-wash sinks with trench drains, a carcass carousel, an overhead shackle line, defeathering (picker) drums, carts, bins and pallet jacks. On day 1 the robot mapped the hall (Section 3.3) and then swabbed four sites, three planned spots chosen by the ranking (Section 3.6) and a deboning cone added by the operator. On day 2 the robot localized in the day-1 map, which was not updated, and swabbed at ten further locations. These day-2 locations differed from the day-1 sites, so that day 2 tested whether the robot, using the unchanged day-1 map, could cope with changes in the scene and still swab accurately.

We report four groups of metrics. For navigation, these are in-place rotation measured by wheel odometry, waypoints reached, the mean distance between interventions, the final goal error and localization recovery after restarts. For swabbing, they are contact on the intended surface, force-confirmed contact (the arm stopped because the force reached 5 N), the stop position relative to the expected surface (contact depth error), the lateral distance from the swab tip at contact to the final target (from forward kinematics of the logged joint angles), the peak force and the arm motion time per touch. For targeting, we report the map-to-reality error removed by the VLM correction and, for map-only and the baselines, whether the 3D target is on the intended surface, whether it is usable (it has a depth reading or, for 3D methods, lies within 3 cm of an observed surface) and its distance to where our swab actually touched. For cost, we report VLM latency and tokens per decision, vision-model CPU time and robot step times.

For the baseline comparison, all methods received the same 11 selection images (4 from day 1 and 7 from day 2; two day-2 touches share one image), the same depth and camera pose, and the same instruction (``the robot will press a swab against \ldots{}''). PIVOT, MOKA, VoxPoser and ReKep were reimplemented following their original papers. VoxPoser was run twice, with OWL-ViT, as published, and with Grounding-DINO in its place. The published methods used GPT-4, GPT-4V or GPT-4o. To compare the methods and not the language models, every language-model call of every method, including our target correction, was sent to Claude Opus 5.5. Each call started a new conversation that contained only the inputs defined by that method, so no method could use the output of another. The map-only baseline takes the target stored in the map for the labeled segment and transforms it into the robot frame with the localized pose. Whether a point was on the intended surface was judged by the VLM from the annotated images and then checked by the operator on all 11 scenes; the operator agreed on every point except the ReKep point on the day-2 trough panel, which was changed to off target. Both the VLM and the operator judged each point against the site-selection guidance and earlier field studies that we also used in Section 5.1 (Carpentier \& Cerf, 2011; Demaître et al., 2021; FDA, 2017; Simmons \& Wiedmann, 2018; Tompkin, 2002; USDA-FSIS, 2014). The ground truth shown in the figures (yellow circle) is the target that Claude Opus 5.5 selected at the stop and that the operator confirmed against the same guidance and studies.

Because each condition had only 4-12 trials, each proportion is reported with a Wilson 95\% confidence interval, which remains accurate for small samples. Claude Opus 5.5 and each baseline were tested on the same scenes, so they were compared with exact paired tests, the McNemar test for whether a point was on target and the Wilcoxon signed-rank test for distances.

\subsection{Mapping and site selection}

The joystick mapping run followed a 50.4 m path in 959 s, observed about 171 m\textsuperscript{2} of the hall in the occupancy grid, and produced 921 map nodes with 130 global and 268 local loop closures. After every restart on both days, including two battery swaps on day 1, the robot re-localized in the map in a median of 1.1 s.

While processing the map, we found and corrected two errors in the camera pose. First, the floor in the exported cloud rose with distance from the camera, because the camera was tilted about 5\textdegree{} downward relative to the robot description. The tilt was attributed to vibration of the camera mount while the robot drove over the plant floor. Such an unintended shift can occur at any time in the field, and it is one reason why the VLM selects the swab target again in the live image at every stop, which compensates for a camera pose error of this size before contact. After the camera poses were corrected, the floor area classed as drivable, that is, free floor wide enough for the robot base to pass, grew from 7.1 m\textsuperscript{2} to 17.7 m\textsuperscript{2}. Second, the camera is bolted to the arm link before the last wrist joint (wrist 2), so it does not rotate with the tool flange, and modeling it on the flange made a flat table top appear tilted. With the camera modeled on the wrist-2 link, the table top measured 0.913 m above the floor against a true 0.90 m.

Figure 3 shows the day-1 map, and of its 338 segments, the VLM labeled 242 from Set-of-Marks keyframes such as Figure 4a (Figure 4b) and rated their risk (Figure 4c). The candidate generator placed 761 swab points, of which 159 (20.9\%) were reachable with the 23 cm swab from a feasible base pose (Figure 5a). Most unreachable candidates lay on the overhead shackle lines, 1.3-2.3 m above the floor (116 points), or under equipment. Of the 142 sites rated 0.8 or higher, none was reachable (98 shackle-line, 25 drain, 8 carousel, 6 product-bin and 5 trough segments). The photo review rejected four of the ranked picks, two ``drain'' points that were plain floor next to the grate, a movable barrel whose surface faced down, and a cart shelf. The final day-1 plan swabbed a stainless table leg (Zone 2), a trench drain in front of a sink (Zone 3) and a stainless table top (Zone 1), plus a deboning cone (Zone 1) added by the operator.

\FloatBarrier
\subsection{Navigation}

To avoid turning the skid-steer base in place, which drags its wheels sideways across the high-friction floor of the plant, the DWA local planner sampled only forward motion (at least 0.08 m/s), and a guard node between the planner and the base blocked any command that would turn in place ($\lvert v\rvert <0.06$ m/s), limited the turn radius to at least 0.75 m and the yaw rate to at most 0.2 rad/s, capped the speed at 0.3 m/s, and stopped the base if the arm left its travel pose. Table 3 summarizes driving on both days, during which no in-place rotation reached the motors in any autonomous drive or approved maneuver; by comparison, the human operator turned in place for 6.6 s while mapping and for 23.4 s while driving between areas on day 2. The guard blocked 525 planner commands that would have turned the robot in place on day 1 and 43 on day 2. The tightest commanded turn radius was exactly the 0.75 m limit, and the maximum yaw rate was 0.08 rad/s. On day 1, the robot reached 26 of 37 waypoints (70.3\%, 95\% CI 54-83\%). The 11 skipped waypoints were in clutter and 24 failed attempts were retried before a waypoint was skipped. On day 2, the operator drove the robot between areas, and the robot drove itself only on the four approach legs from a stop near a swab area to the swab spot, where it reached 6 of 7 waypoints. The arm stayed in its travel pose throughout every robot-driven segment, and there were no collisions.

\begin{table}[!htb]
\centering
\caption{Navigation on day 1 (map built and used the same day) and day 2 (day-1 map reused).}
\label{tab:3}
\footnotesize
\setlength{\tabcolsep}{4pt}
\begin{tabular}{>{\raggedright\arraybackslash}p{0.352\linewidth}>{\raggedright\arraybackslash}p{0.294\linewidth}>{\raggedright\arraybackslash}p{0.294\linewidth}}
\toprule
\textbf{Metric} & \textbf{Day 1} & \textbf{Day 2} \\
\midrule
Autonomous driving & 81.2 m in 1278 s; 8 segments & 16.5 m in 240 s; 4 approach legs (operator drove between areas) \\
Waypoints reached & 26 / 37 = 70.3\% (CI 54-83\%) & 6 / 7 = 85.7\% (CI 49-97\%) \\
Operator joystick driving & mapping run only (50.4 m) & 63.3 m between swab areas \\
In-place rotation, robot-driven & 0 s & 0 s \\
In-place rotation, human-driven & 6.6 s (mapping) & 23.4 s \\
Spin requests blocked by the guard & 525 & 43 \\
Tightest commanded turn radius; max yaw rate & 0.75 m; 0.08 rad/s & 0.75 m; 0.08 rad/s \\
Interventions & 19 over 81.2 m (one per 4.3 m) & operator drove between areas \\
Final base-pose error at swab stops & 0.17 m, 0.10 m & 0.10, 0.15, 0.12 m \\
Localization fixes; correction jump, median & 75 \textpm{} 14 per min; 6 mm & 59 per min; 4 mm \\
Arm in travel pose while robot-driven; collisions & 100\%; 0 & 100\%; 0 \\
\bottomrule
\end{tabular}
\par\vspace{2pt}\noindent\begin{minipage}{\linewidth}\scriptsize Heading at the goal is free by design (no rotation), so only the position error is reported. The front lidar's raw minimum was exactly 0.40 m in every segment (probably the minimum range reported by the sensor), so obstacle clearance is not reported.\end{minipage}
\end{table}

\FloatBarrier
\subsection{Swabbing results}

Table 4 lists all 12 swab attempts, and Figures 6 and 7 show examples. Over both days, 8 of 12 attempts touched the intended surface (67\%, 95\% CI 39-86\%). Eight were force-confirmed, meaning the arm stopped at the 5 N threshold before the 4 cm overshoot limit. The two measures overlap but are not identical, since the deboning cone was touched lightly but its soft foam never reached 5 N, and two drum attempts were force-confirmed on the wrong part, a raised finger mount and the finger next to the chosen one.

\begin{table}[!htb]
\centering
\caption{All swab attempts. Correction is the distance between the map-derived (day 1) or first-view (day 2) target and the VLM-corrected target. Stop is the tip position at the stop relative to the expected surface (+ before, \textminus{} past). Tip-to-target is the lateral distance from the swab tip at contact to the final target.}
\label{tab:4}
\footnotesize
\setlength{\tabcolsep}{4pt}
\begin{tabular}{>{\raggedright\arraybackslash}p{0.048\linewidth}>{\raggedright\arraybackslash}p{0.127\linewidth}>{\raggedright\arraybackslash}p{0.109\linewidth}>{\raggedright\arraybackslash}p{0.086\linewidth}>{\raggedright\arraybackslash}p{0.075\linewidth}>{\raggedright\arraybackslash}p{0.055\linewidth}>{\raggedright\arraybackslash}p{0.062\linewidth}>{\raggedright\arraybackslash}p{0.068\linewidth}>{\raggedright\arraybackslash}p{0.110\linewidth}>{\raggedright\arraybackslash}p{0.061\linewidth}}
\toprule
\textbf{Day} & \textbf{Target (zone)} & \textbf{Selection view} & \textbf{Correction (mm)} & \textbf{Contact} & \textbf{Stop (cm)} & \textbf{Peak |F| (N)} & \textbf{Tip-to-target (mm)} & \textbf{On intended surface} & \textbf{Arm motion (s)} \\
\midrule
1 & Table leg (Z2) & travel view + lidar & 177 & force & +1.0 & 20.2 & 10 & yes & 89 \\
1 & Trench drain (Z3) & wrist, 0.39 m & 83 & force & \textminus{}0.5 & 17.1 & 5 & yes & 99 \\
1 & Deboning cone (Z1) & wrist close-up, 0.30 m & 145 & light, visual & - & 2.7 & 37 & yes (light) & 129 \\
1 & Table top (Z1) & wrist camera & 97 & none & \textminus{}4.0 & 2.2 & - & no, slid past rolled edge & 116 \\
2 & Table leg (Z2) & travel view, 4.2 m & 194 & force & 0.0 & 11.7 & 0.4 & yes & 71 \\
2 & Trough front panel (Z2) & wrist & 39 & none (slid) & \textminus{}4.0 & 3.7 & 39.5 & unclear & 94 \\
2 & Shackle prong (Z1) & wrist, 45\textdegree{} up & 95 & none (swung) & \textminus{}4.0 & 3.7 & 39.6 & yes & 78 \\
2 & Drum outside, 1st (Z2) & travel view & 35 & force & +1.0 & 5.1 & 10.3 & no, finger mount & 57 \\
2 & Drum outside, retry (Z2) & travel view & 20 & force & \textminus{}0.5 & 20.0 & 4.6 & yes & 64 \\
2 & Drum inside, picker finger (Z1) & wrist, looking in & 37 & force & +1.5 & 6.8 & 16.3 & no, next finger & 24 \\
2 & Table top (Z1) & wrist, looking down & 45 & force & +1.5 & 11.9 & 15.1 & yes & 23 \\
2 & Carousel basin floor (Z3) & wrist, looking down & kept & force & +1.0 & 9.4 & 10.2 & yes & 26 \\
\bottomrule
\end{tabular}
\end{table}

\begin{figure}[!htb]
\centering
\includegraphics[width=\linewidth]{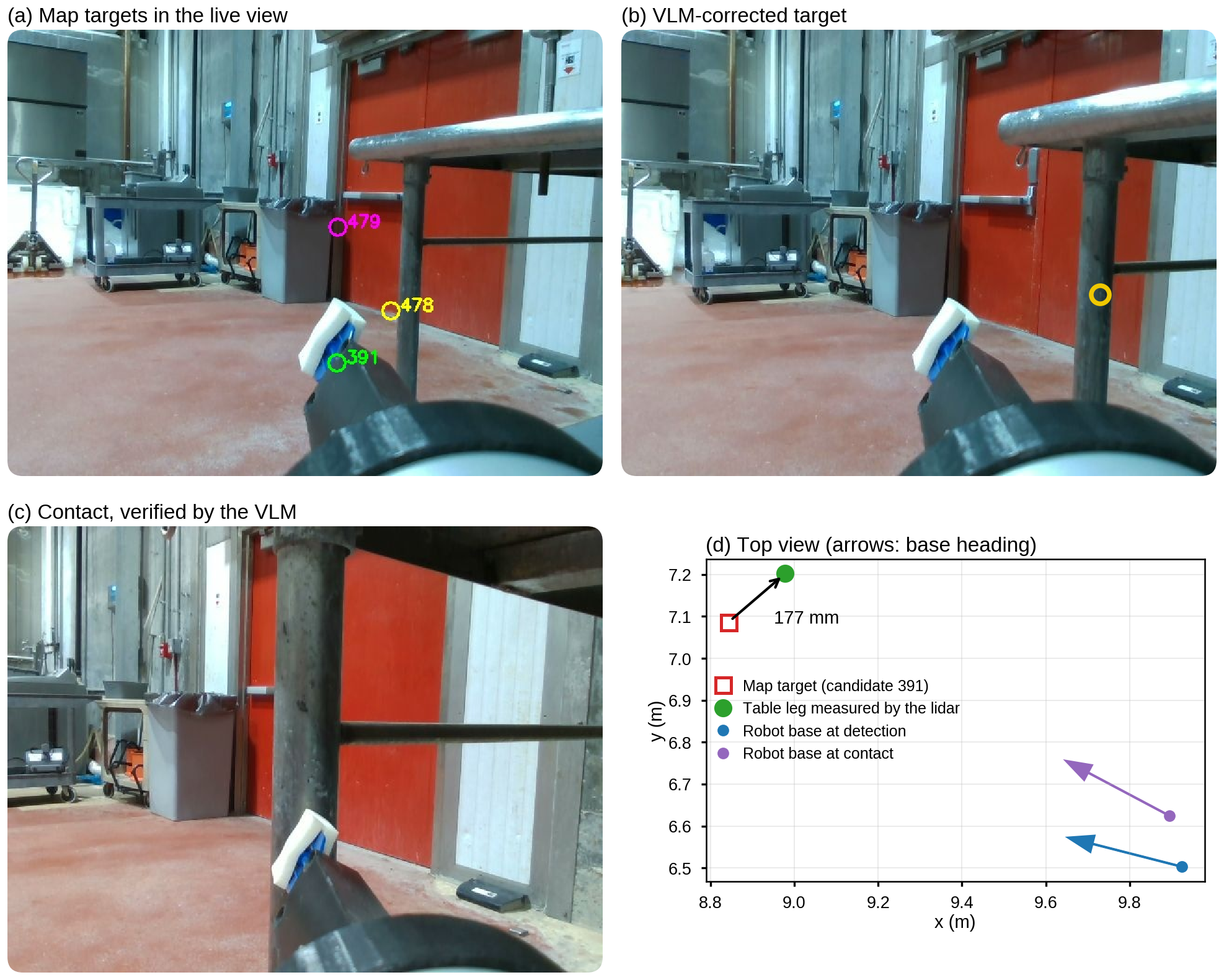}
\caption{Day-1 table leg. (a) The three map candidates on the table-leg segment, labeled with their candidate numbers 391, 478 and 479, projected into the live view fell on the door, the floor and the robot's own tool, and candidate 391 lay 177 mm from the real leg. (b) The VLM correction moved the target onto the leg (yellow circle, ground truth), using the lidar and the live image. (c) The arm made force-confirmed contact 1.0 cm before the expected surface, and the VLM confirmed the contact. (d) Top view of the map target, the leg measured by the lidar and the robot base at detection and at contact, with arrows showing the base heading. The base stands about 1.1 m from the leg because the arm reaches the leg from there, so these positions are not targeting errors.}
\label{fig:6}
\end{figure}

For the eight force-confirmed contacts, the stop lay a mean 0.9 cm from the expected surface (maximum 1.5 cm). The lateral distance from the swab tip to the final target had a median of 10.1 mm (range 0.4-16.3 mm), well inside the 10 \texttimes{} 10 cm swab patch. Over all eight day-2 touches (Figure 7), the median tip-target distance was 12.7 mm (range 0.4-39.6 mm). The two largest values, about 40 mm, occurred on the trough panel, where the swab slid over its lower edge, and on the free-hanging shackle, which swung away when it was pressed (Figure 7d). From the contact image and the force log, the VLM correctly judged the contact on target and explained that the low 3.7 N peak and the 4 cm overshoot fit a freely hanging shackle being pushed away, not a missed surface. A fixed force threshold alone could not distinguish these two cases. Peak force at force-confirmed contacts had a median of 11.8 N (range 5.1-20.2 N); force is checked between 5 mm steps, so it overshoots the 5 N threshold by an amount that depends on surface stiffness.

The four misses show the limits of a point target on industrial equipment. The day-1 table-top target was on a rolled rim, and the swab slid past the edge. The first day-2 drum target was placed on a raised finger mount beside the chosen bare-steel gap, and the retry at the gap center succeeded (Figure 7c). Inside the drum, the picker fingers are about 2 cm apart, so a 16 mm tip error put the foam on the neighboring finger (Figure 7f). On the narrow trough panel, the swab slid over the lower edge. In every case the contact verdict of the VLM matched the contact image.

\begin{figure}[!htb]
\centering
\includegraphics[width=\linewidth]{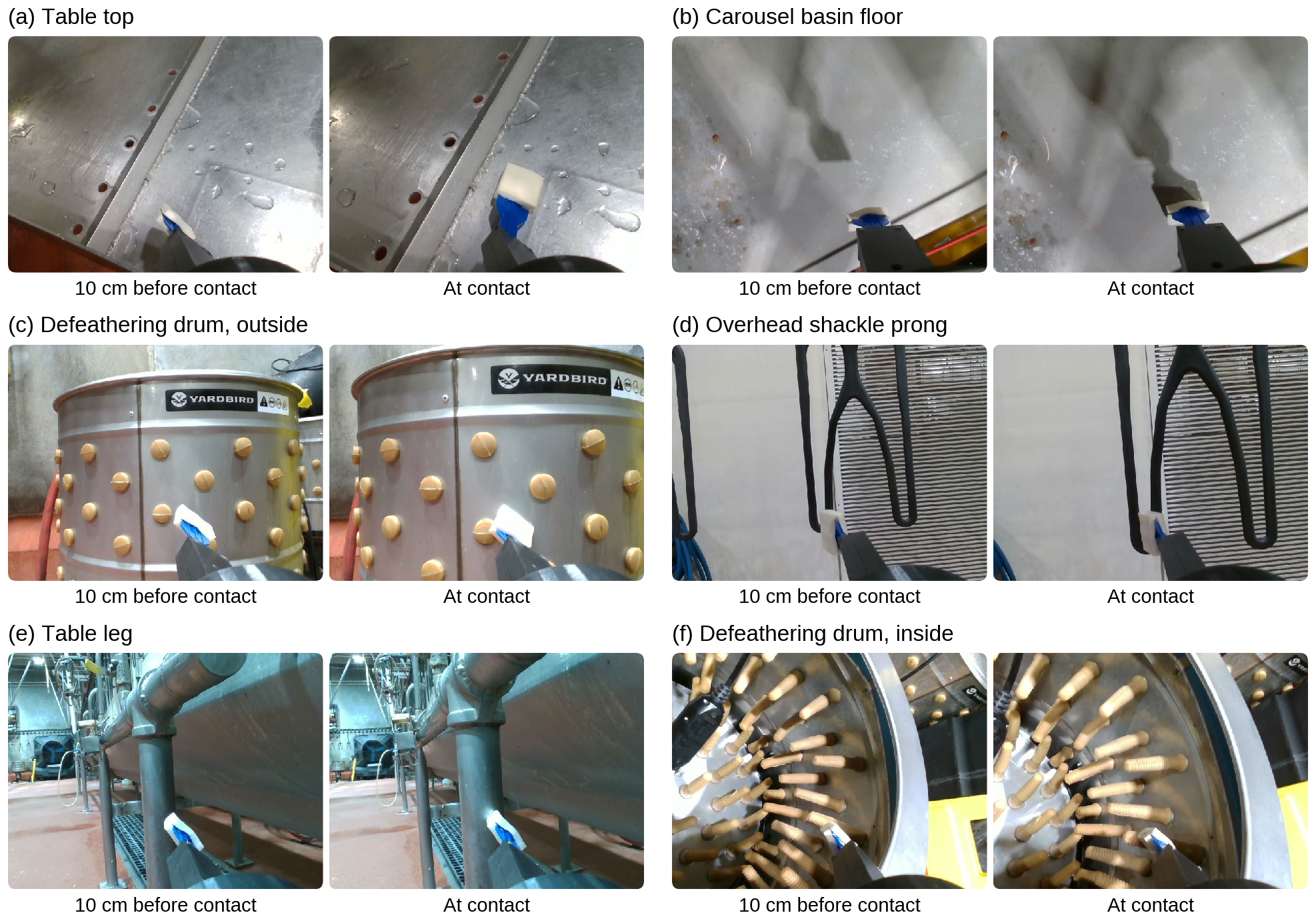}
\caption{Day-2 swab attempts. Each pair shows the view 10 cm before contact and at contact. (a) Table top seen from above, where the target moved 45 mm off a weld ridge; (b) carousel basin floor; (c) defeathering drum, outside, retry; (d) overhead shackle prong, found by tilting the camera 45\textdegree{} up; (e) table leg chosen from 4.2 m; (f) inside the drum, where the foam touched the finger next to the chosen one.}
\label{fig:7}
\end{figure}

\FloatBarrier
The time per swab was set by the arm and not by the VLM. Arm motion took a mean of 108 \textpm{} 18 s per touch on day 1 and a median of 61 s on day 2, and the logged robot steps for one spot took a median of 174 s on day 2. Robot step medians on day 2 were 18 s to plan, 27 s to move to the pre-touch pose, 27 s to touch and 45 s to retract. Each VLM decision took 7-9 s (Section 4.5).

\FloatBarrier
\subsection{Comparison with VLM point-selection baselines}

Table 5 compares the methods on the 11 selection images, and Figure 8 shows four scenes. The Claude Opus 5.5 target was on the intended surface in all 11 scenes (95\% CI 74-100\%). PIVOT and MOKA were on target in 8, ReKep in 7, VoxPoser with Grounding-DINO in 3, and VoxPoser as published in only one. With 11 paired scenes, the difference from Claude Opus 5.5 is significant for both VoxPoser variants (exact McNemar p = 0.002 and 0.008). It is not significant for PIVOT, MOKA or ReKep (p = 0.25, 0.25 and 0.13).

\begin{table}[!htb]
\centering
\caption{Target selection on the 11 field images (4 scenes on day 1 and 7 on day 2). Distance is the median distance from the method's usable 3D target to where our swab touched.}
\label{tab:5}
\footnotesize
\setlength{\tabcolsep}{4pt}
\begin{tabular}{>{\raggedright\arraybackslash}p{0.203\linewidth}>{\raggedright\arraybackslash}p{0.178\linewidth}>{\raggedright\arraybackslash}p{0.136\linewidth}>{\raggedright\arraybackslash}p{0.110\linewidth}>{\raggedright\arraybackslash}p{0.152\linewidth}>{\raggedright\arraybackslash}p{0.102\linewidth}}
\toprule
\textbf{Method} & \textbf{On intended surface, day 1; day 2} & \textbf{Total (Wilson 95\% CI)} & \textbf{Usable 3D target, total} & \textbf{Distance to contact, day 1; day 2 (mm)} & \textbf{McNemar p vs Claude Opus 5.5 (11 paired scenes)} \\
\midrule
Map-only & 1 / 3 (day-1 scenes with a map entry) & - & 0 / 3 & 203 (n = 2); see Section 4.6 & - \\
PIVOT & 3 / 4; 5 / 7 & 8 / 11 (43-90\%) & 8 / 11 & 87; 100 & 0.25 \\
MOKA & 4 / 4; 4 / 7 & 8 / 11 (43-90\%) & 7 / 11 & 43; 157 & 0.25 \\
VoxPoser (OWL-ViT, as published) & 1 / 4; 0 / 7 & 1 / 11 (2-38\%) & 1 / 11 & n/a & 0.002 \\
VoxPoser (Grounding-DINO) & 2 / 4; 1 / 7 & 3 / 11 (10-57\%) & 3 / 11 & 48; 242 (n = 1) & 0.008 \\
ReKep & 4 / 4; 3 / 7 & 7 / 11 (35-85\%) & 7 / 11 & 65; 135 & 0.13 \\
\textbf{Claude Opus 5.5 (VLM correction)} & 4 / 4; 7 / 7 & \textbf{11 / 11 (74-100\%)} & 11 / 11 & \textbf{10; 61} & - \\
\bottomrule
\end{tabular}
\end{table}

\begin{figure}[!htb]
\centering
\includegraphics[width=0.8\linewidth]{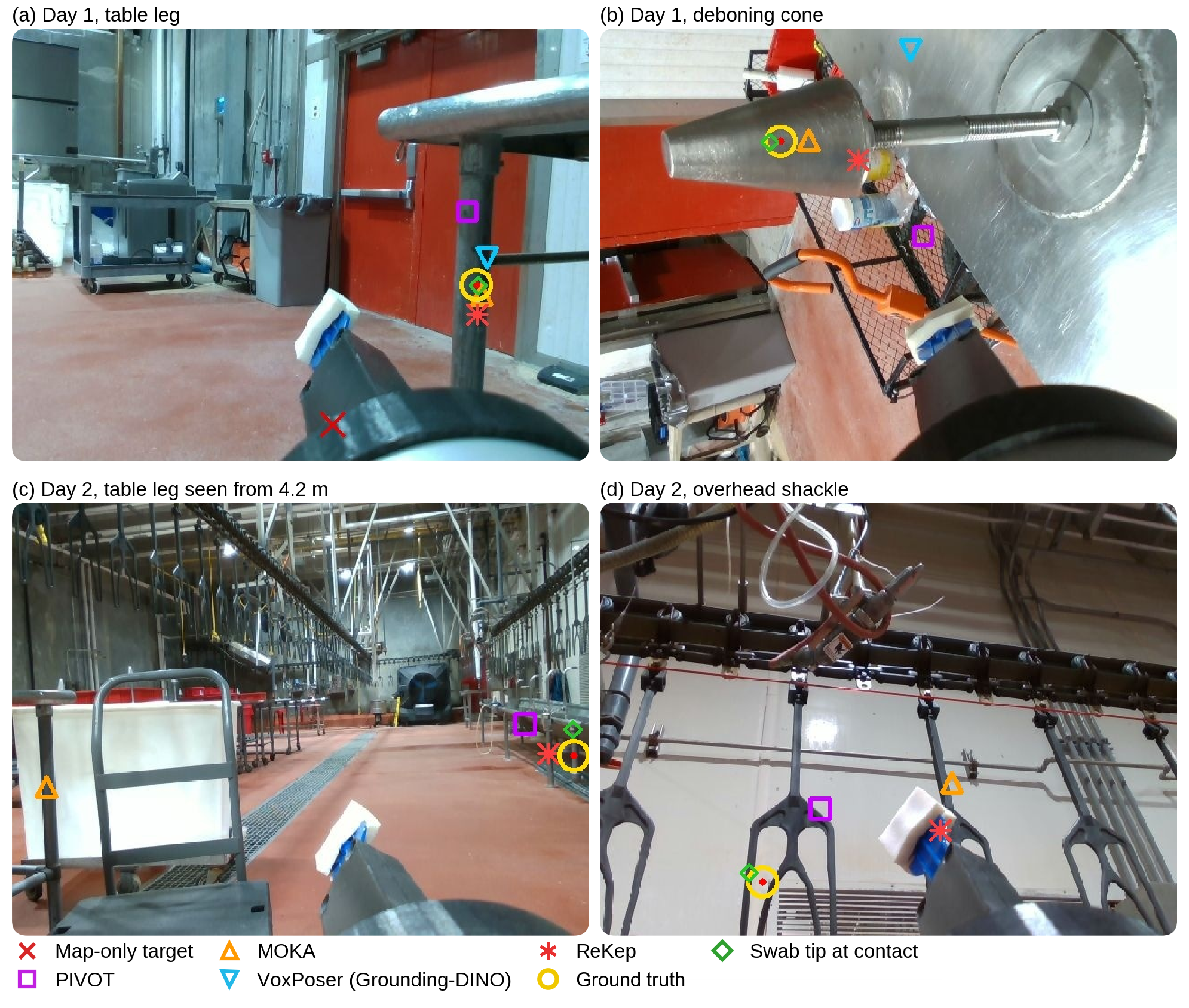}
\caption{Target points of all methods on four field images. (a) day-1 table leg, (b) day-1 deboning cone, (c) day-2 table leg chosen from 4.2 m, (d) day-2 overhead shackle. Each marker is the target point chosen by one method, as given in the legend below the panels. The yellow circle is the ground truth and the green diamond is where the swab tip actually touched. In (b) the map held no entry for the cone, so there is no map-only point.}
\label{fig:8}
\end{figure}

The baseline failures fall into four groups. First, open-vocabulary detection fails on distant industrial objects. OWL-ViT scored at most 0.03 for ``table leg'', ``drain grate'' and ``cone'' and could not read the long trough description (16-token limit), so VoxPoser as published found no target in 7 of 11 scenes, and Grounding-DINO boxed the wrong object in 3 of 7 day-2 scenes. Second, a text-only planner cannot see geometry, so VoxPoser aimed at the top of the bounding box and placed both table-top goals 9 cm above the table. Third, ReKep has no filter for the robot body, and 2 of its 7 day-2 goals were placed on the swab in front of the camera. Fourth, random sampling misses small targets. MOKA and ReKep found the deboning cone by placing candidates on the object first, whereas PIVOT never did.

Claude Opus 5.5 also had the lowest cost per target. It needs one VLM call and no extra vision models, because live depth and the robot's own geometry provide the 3D grounding that the baselines obtain from detectors and segmenters. Its total compute per target was 4.0 s, against 9.3-17.4 s for the single-call baselines, 12.1 s for the three rounds of PIVOT and 71.5 s for ReKep, most of it automatic segmentation (Table 6). Every robot step took longer than any VLM decision, so VLM latency did not limit the swab rate.

\begin{table}[!htb]
\centering
\caption{Cost per target. Extra time and tokens subtract a calibration call that only reads the image and replies ``OK'' (3.1-3.4 s, about 31,400 tokens), which is the same for every method. Day-2 values unless stated.}
\label{tab:6}
\footnotesize
\setlength{\tabcolsep}{4pt}
\begin{tabular}{>{\raggedright\arraybackslash}p{0.150\linewidth}>{\raggedright\arraybackslash}p{0.097\linewidth}>{\raggedright\arraybackslash}p{0.106\linewidth}>{\raggedright\arraybackslash}p{0.088\linewidth}>{\raggedright\arraybackslash}p{0.326\linewidth}>{\raggedright\arraybackslash}p{0.114\linewidth}}
\toprule
\textbf{Method} & \textbf{VLM calls} & \textbf{Extra VLM time (s)} & \textbf{Extra tokens} & \textbf{Vision models (CPU time per image)} & \textbf{Compute per target (s)} \\
\midrule
PIVOT & 3, sequential & 12.1 & 1229 & none & 12.1 \\
MOKA & 1 & 2.6 & 315 & Grounding-DINO 8.0~s + SAM (box) 6.8~s & 17.4 \\
VoxPoser (OWL-ViT) & 1 & 2.0 & 582 & OWL-ViT 0.55~s + SAM (box) 6.8~s & 9.3 \\
VoxPoser (Grounding-DINO) & 1 & 2.0 & 582 & Grounding-DINO 8.0~s + SAM (box) 6.8~s & 16.8 \\
ReKep & 1 & 5.1 & 1027 & SAM (automatic) 66.2~s + DINOv2 0.2~s & 71.5 \\
\textbf{Claude Opus 5.5, choosing the point} & 1 & 4.0 & 742 & none & \textbf{4.0} \\
Claude Opus 5.5, close-up correction & 1 & 6.2 & 991 & none & 6.2 \\
Claude Opus 5.5, contact verification & 1 & 5.9 & 1458 & none & 5.9 \\
\bottomrule
\end{tabular}
\par\vspace{2pt}\noindent\begin{minipage}{\linewidth}\scriptsize Vision models ran on the laptop CPU (6 threads), because the 4 GB GPU ran out of memory. For Claude Opus 5.5, values are medians of 16 selection, 7 correction and 8 verification calls logged on day 2. Over the whole run the laptop CPU load had a median of 18.5\% (95th percentile 50\%) and RAM a median of 8.5 GB.\end{minipage}
\end{table}

\FloatBarrier
\subsection{Map-only targeting versus VLM correction}

The baselines all choose their point in the live image. This section asks how much the VLM correction gains over taking the target directly from the map. On day 1, the map placed all four targets on the wrong surface, 83-177 mm from the real one (mean 125 \textpm{} 43 mm), which is more than the size of the swab patch. The map-only target was on the robot's own swab holder in front of a door (table leg), on bare floor beside the grate (drain), and on a background cart 1.37 m behind the target (deboning cone, which had no map entry); Figure 9 shows these cases. In 2 of the 4 scenes, live depth at the uncorrected target was more than 1 m beyond the expected surface, so a depth check alone would have caught the error. In the other two, the depth at the wrong point lay close to the expected surface, so a depth check would have accepted it, and only the image revealed the error.

\begin{figure}[!htb]
\centering
\includegraphics[width=\linewidth]{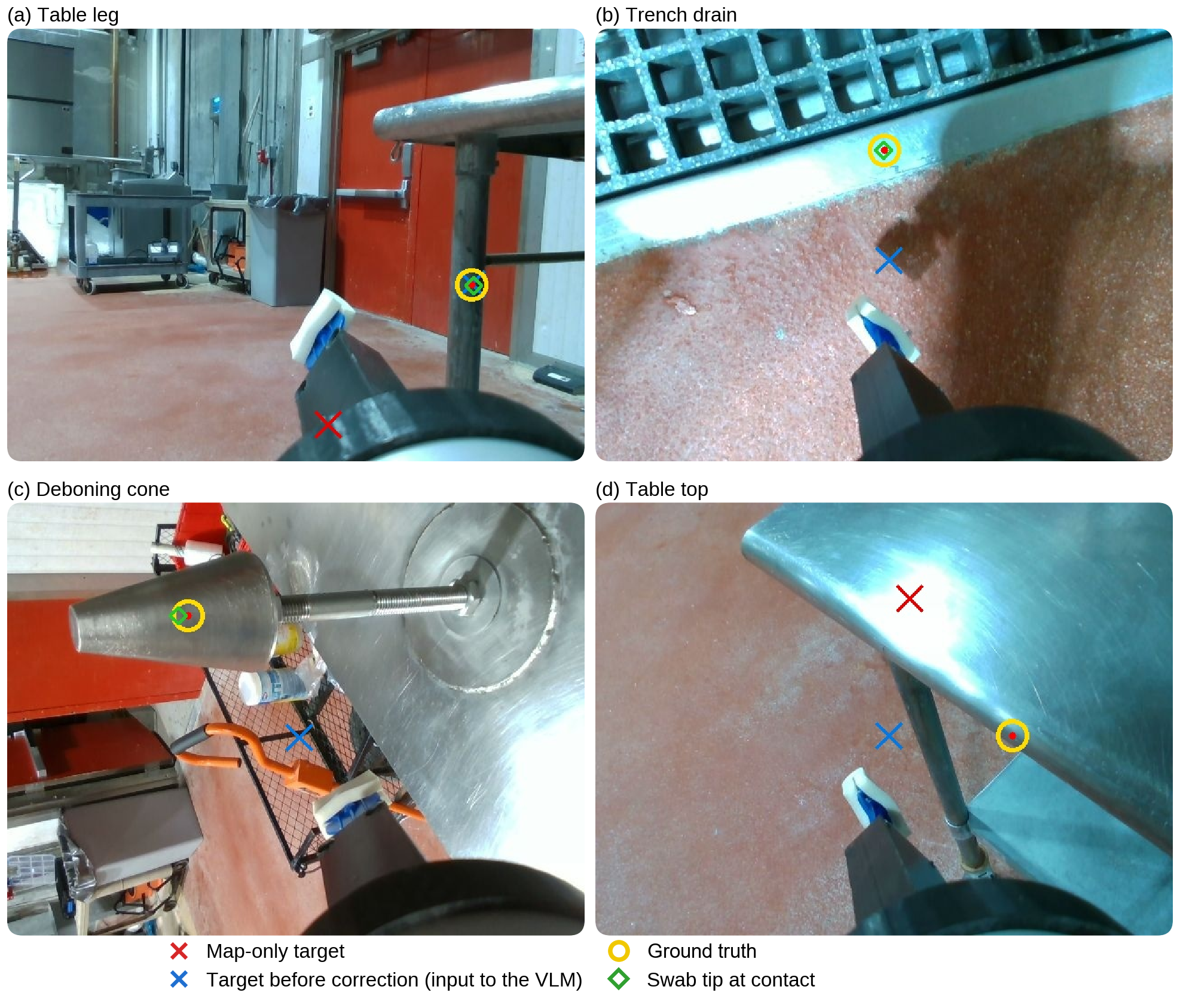}
\caption{Targets before and after the VLM correction in the four day-1 images that Claude Opus 5.5 used for the correction. The red cross is the map-only target, the stored map point transformed with the current localization. The blue cross is the target handed to the VLM at the stop, which is the map target for the drain and an earlier estimate from the lidar or from a farther camera view in the other scenes. The yellow circle is the ground truth, and the green diamond is the swab tip at contact. (a) table leg, where the map target falls on the robot's own tool; (b) trench drain, bare floor beside the grate; (c) deboning cone, with no map entry, where the first estimate fell on a background cart; (d) table top, where both targets were on the top but the corrected point was on the rolled rim, and the swab missed.}
\label{fig:9}
\end{figure}

Table 7 pairs the two methods on every spot where both have a target and a real contact exists. On day 2, the map-only target is taken as a best case, the point of the matching labeled day-1 segment nearest to the real contact, which a real map-only planner could not improve on. Over the 8 paired spots, the median distance to the actual contact was 168 mm for map-only and 13 mm for the corrected target. The corrected target was closer at every spot (exact Wilcoxon signed-rank p = 0.008). For fixed equipment that did not move, the map-only miss was 69-77 mm. For the free-swinging shackle it was 219 mm, and for the drum that had moved overnight, 1.6-1.7 m (Section 4.7).

\begin{table}[!htb]
\centering
\caption{Distance from the target to the actual swab contact, map-only versus VLM-corrected, on the 8 paired spots.}
\label{tab:7}
\footnotesize
\setlength{\tabcolsep}{4pt}
\begin{tabular}{>{\raggedright\arraybackslash}p{0.056\linewidth}>{\raggedright\arraybackslash}p{0.148\linewidth}>{\raggedright\arraybackslash}p{0.177\linewidth}>{\raggedright\arraybackslash}p{0.204\linewidth}>{\raggedright\arraybackslash}p{0.315\linewidth}}
\toprule
\textbf{Day} & \textbf{Spot} & \textbf{Map-only $\rightarrow$ contact (mm)} & \textbf{VLM-corrected $\rightarrow$ contact (mm)} & \textbf{Reading} \\
\midrule
1 & Table leg & 220 (xy) & 10 & map target on the robot's own tool \\
1 & Trench drain & 80 & 5 & map target on bare floor \\
1 & Deboning cone & 116 (xy) & 37 (incl. 4 cm overshoot) & no map entry; first estimate on a background cart \\
2 & Table leg & 77 & 0.4 & fixed leg; map target close \\
2 & Table top & 69 & 15.1 & table at its mapped position \\
2 & Shackle prong & 219 & 39.6 & free-swinging shackle \\
2 & Drum outside & 1615 & 4.6 & drum moved overnight \\
2 & Drum inside & 1736 & 16.3 & drum moved overnight \\
 & \textbf{Median (n = 8)} & \textbf{168} & \textbf{13} & Wilcoxon signed-rank, exact p = 0.008 \\
\bottomrule
\end{tabular}
\par\vspace{2pt}\noindent\begin{minipage}{\linewidth}\scriptsize Not paired are the day-1 table top (no contact by either), and the day-2 trough panel and basin floor (no matching segment in the day-1 map). Day-2 map-only values are best cases.\end{minipage}
\end{table}

\FloatBarrier
\subsection{Cross-day change}

Day 2 tested whether the robot could still work with the unchanged day-1 map after the plant had changed. Five of the ten day-2 stops aligned with the day-1 map, with 45-75\% of points within 5 cm of a map surface. The other five viewed areas with little map coverage or had localization errors too large to correct. The robot nevertheless localized in the day-1 map at every restart (Section 4.2).

The one confirmed change was the defeathering drum that the robot swabbed on day 2, which was not in the day-1 map at that position (Figures 10 and 11). The best-case map-only target therefore missed the drum by 1.6-1.7 m, while the VLM, working from the live image, put the swab on the drum. Two other day-2 areas, the trough panel and the carousel basin, were not covered by the map at all, and both were reached because the VLM chose the spot in the live image.

\begin{figure}[!htb]
\centering
\includegraphics[width=\linewidth]{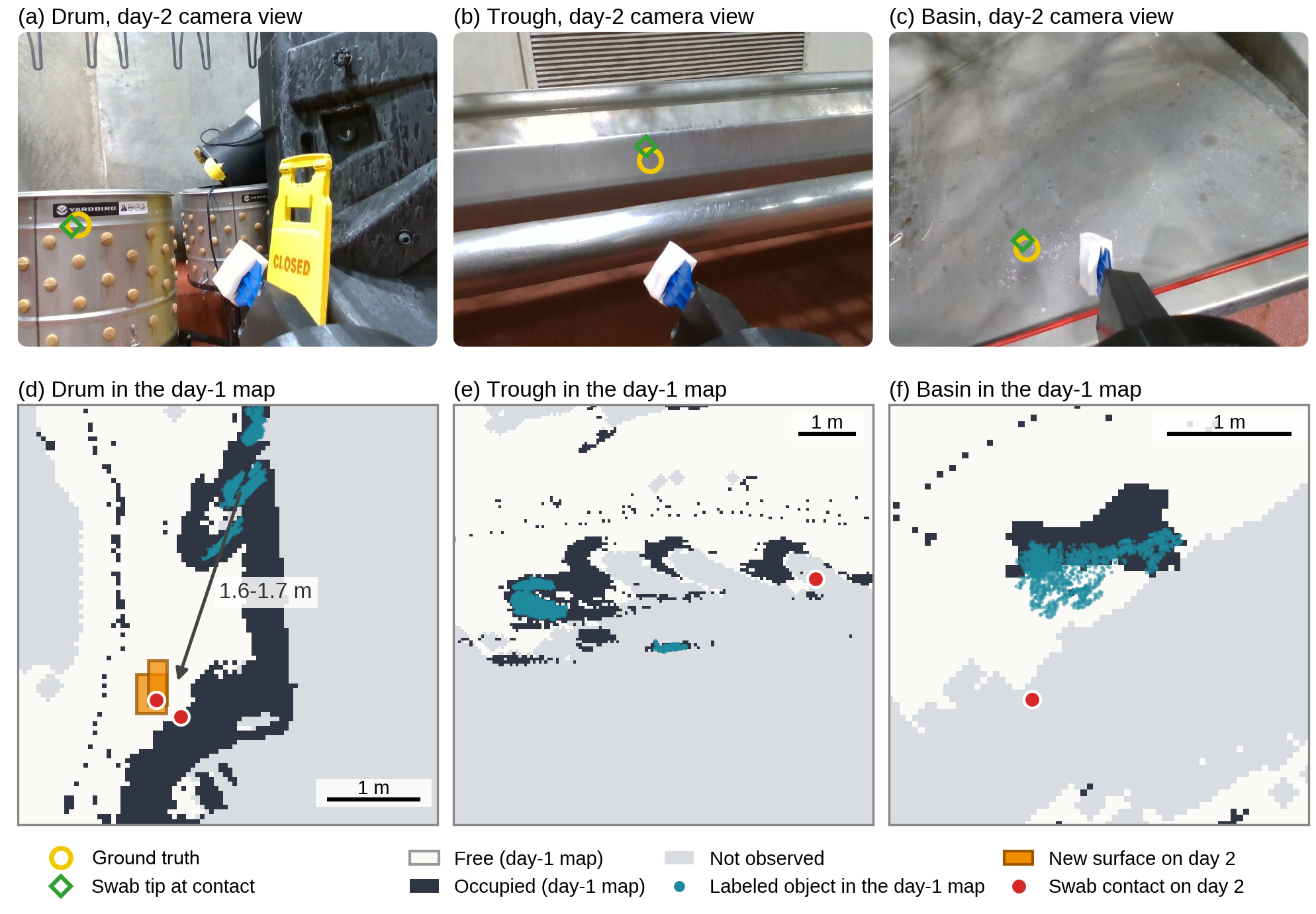}
\caption{Day-2 swab sites compared with the day-1 map. (a-c) Day-2 camera views with the ground truth (yellow circle), selected by Claude Opus 5.5 and the operator, and the swab tip at contact (green diamond). (d-f) The day-1 occupancy grid (white free, dark occupied, gray never observed) with the day-2 contacts (red dots). In (d), both drum contacts lie on cells the map recorded as free, and the drum as labeled in the map (teal) is about 2 m away. In (e) and (f), the trough and basin contacts fall in areas the day-1 map never observed, so the map held no target there, and both spots were chosen from the live image.}
\label{fig:10}
\end{figure}

\begin{figure}[!htb]
\centering
\includegraphics[width=0.68\linewidth]{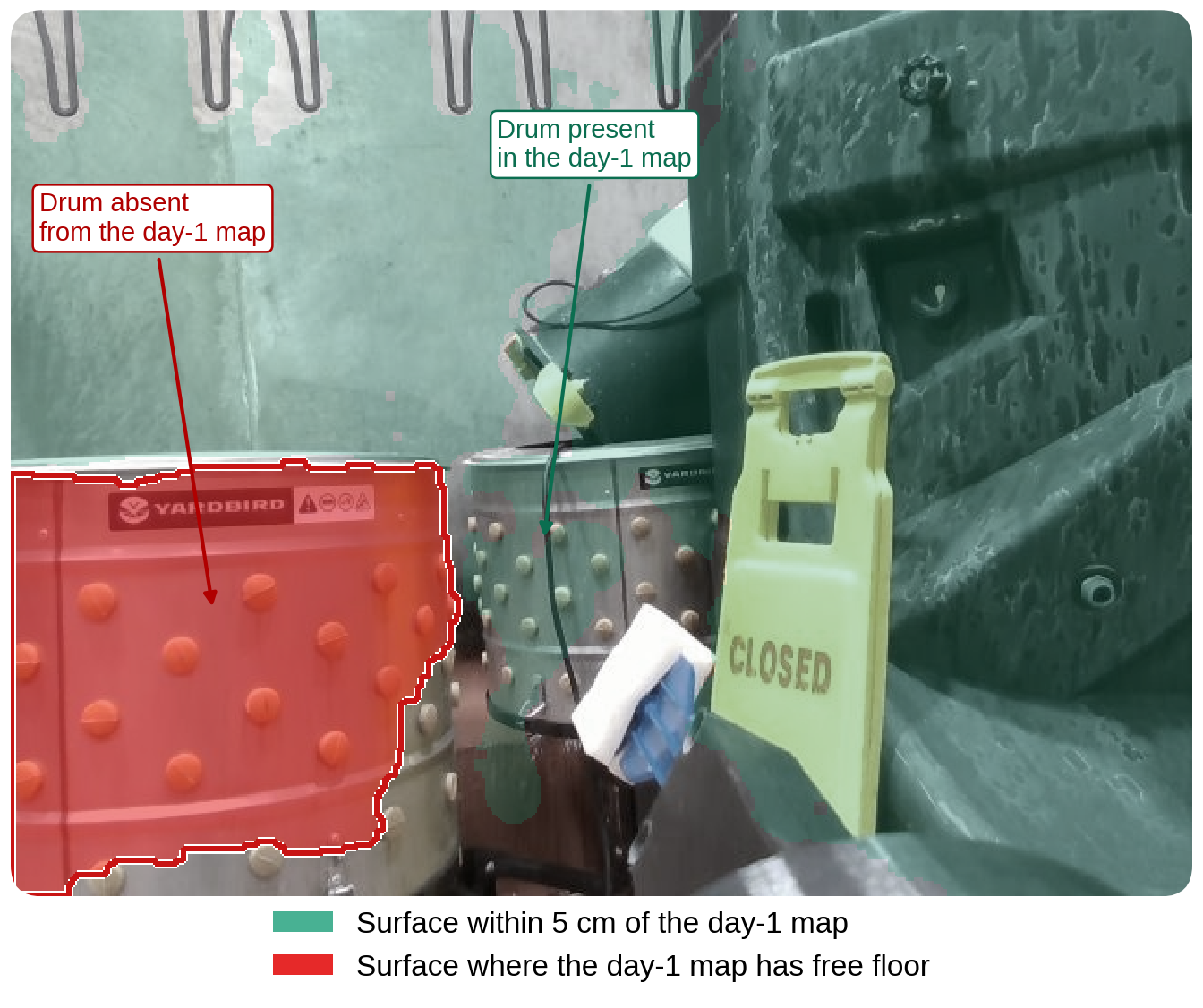}
\caption{Day-2 travel-camera view at the drum stop, compared with the day-1 map. Surfaces within 5 cm of the day-1 map are tinted green. The front drum (red outline) stands where the map has free floor, while the second drum matches the map.}
\label{fig:11}
\end{figure}

\FloatBarrier
\section{Discussion}

This section first checks the chosen sites against the sampling evidence (Section 5.1) and then discusses what reusing one map in a changing plant showed (Section 5.2). Section 5.3 turns to the reach of the robot. Section 5.4 compares our results with those of related studies, and Section 5.5 states the limitations of the study and the future work they lead to.

\subsection{Do the chosen sites agree with the sampling evidence?}

The risk prior is not calibrated against swab results, so we checked the sites the robot actually swabbed against the manual-sampling literature (Table 8). We call a site a strong match if its type is among the most often positive in the studies. We call it expected if it is a food-contact surface that guidance requires to be sampled even though it tests positive less often. We call it partial if the object is right but the exact point is not where the evidence points. Of the 11 targets, 4 were strong matches, 3 were expected Zone 1 checks and 4 were partial. The zone quota covers all zones as the guidance requires, and it puts the most samples in Zone 3, where the surveys find the most positives (Demaître et al., 2021; Gudbjörnsdóttir et al., 2004). Two partial matches can be resolved easily, because the evidence points to the leg-to-floor joint, not the middle of a table leg (Carpentier \& Cerf, 2011; Tompkin, 2002), so the candidate generator should favor the leg foot. This agreement suggests that a general-purpose VLM can apply the published sampling evidence without data from the plant, although the sites still need to be validated with assays (Section 5.5).

\begin{table}[!htb]
\centering
\caption{The swabbed targets against the manual-sampling evidence.}
\label{tab:8}
\footnotesize
\setlength{\tabcolsep}{4pt}
\begin{tabular}{>{\raggedright\arraybackslash}p{0.223\linewidth}>{\raggedright\arraybackslash}p{0.056\linewidth}>{\raggedright\arraybackslash}p{0.074\linewidth}>{\raggedright\arraybackslash}p{0.464\linewidth}>{\raggedright\arraybackslash}p{0.083\linewidth}}
\toprule
\textbf{Target (day)} & \textbf{Zone} & \textbf{Risk prior} & \textbf{Evidence} & \textbf{Match} \\
\midrule
Trench drain in front of the sink (1) & Z3 & 0.86 & Drains are the most often positive site (Demaître et al., 2021; Gudbjörnsdóttir et al., 2004); colonized a new chicken plant (Berrang et al., 2010); harbor \textit{Listeria} (Zhao et al., 2006); spraying spreads it (Berrang \& Frank, 2012) & strong \\
Shackle prong (2) & Z1 & 0.86 & Among the most contaminated transport parts after cleaning (Zeng et al., 2021); insufficiently cleaned (Moazzami et al., 2023) & strong \\
Defeathering drum, picker finger (2) & Z1 & n/a* & Plucking machine the most contaminated processing machine (Zeng et al., 2021); fingers insufficiently cleaned (Moazzami et al., 2023) & strong \\
Carousel basin floor (2) & Z3 & n/a* & Floors and wet areas under equipment often positive (Demaître et al., 2021; Gudbjörnsdóttir et al., 2004) & strong \\
Stainless table top (1, 2) & Z1 & 0.78 & Zone 1 must be sampled (USDA-FSIS, 2014; FDA, 2017) but is positive less often than Zone 3, 6\% against 26\% (Demaître et al., 2021) & expected \\
Deboning cone (1) & Z1 & n/a & Food-contact surface that holds carcasses; Zone 1 verification site (USDA-FSIS, 2014; FDA, 2017) & expected \\
Defeathering drum, outside (2) & Z2 & n/a* & Correct machine (Zeng et al., 2021), but the evidence concerns the fingers inside & partial \\
Table leg, about 0.5 m up (1, 2) & Z2 & 0.62 & Harbourage is at the leg-to-floor joint (Carpentier \& Cerf, 2011; Tompkin, 2002); we swabbed mid-leg & partial \\
Trough front panel (2) & Z2 & 0.72 & Next to product and wet, but the evisceration area was positive less often than the plucking area, 1.5\% against 10.4\% (Zeng et al., 2021) & partial \\
\bottomrule
\end{tabular}
\par\vspace{2pt}\noindent\begin{minipage}{\linewidth}\scriptsize * Not in the day-1 map (the drum had moved; the basin was not mapped), so no map risk score. The table top and table leg were each swabbed on both days, giving 11 targets in 9 rows.\end{minipage}
\end{table}

\FloatBarrier
\subsection{Reusing one map in a plant that changes}

Day 2 tested the map as it would be used in practice, built once and reused while the plant changes. The results show that the map and the live image did different jobs. The map was sufficient to plan routes, to identify which kind of surface to swab, and to localize the robot after every restart, but it was not accurate enough to determine where the swab should be placed. Even on equipment that had not moved, map-only targets missed the contact by 69-77 mm, close to the width of the swab patch, because depth on wet stainless steel offsets the map. On the moved drum the miss grew to 1.6-1.7 m, and two of the areas swabbed on day 2 were never in the map. A depth check alone would not have caught all of these errors, since in two of the four day-1 scenes, the depth at the wrong point lay close to the expected surface and only the image revealed the error (Section 4.6). The baseline comparison supports the same conclusion. Because the VLM baselines also choose their points in the live image, a moved object affects them no more than Claude Opus 5.5. What fails on moved equipment is targeting from the map, not targeting from the live image.

Change-aware mapping could close part of this gap. Khronos and DovSG update a map when objects appear, disappear or move (Schmid et al., 2024; Yan et al., 2024), but they detect change from depth and free space, the cues that fail on wet steel, and our own geometric check could confirm only one change with confidence. Until such methods are shown in food plants, checking the target in the live image at every stop is the safer design, and updating the map from the change seen at each visit is left to future work (Section 5.5).

\subsection{Reachability limits the highest-risk sites}

The sites with the strongest evidence were also the hardest for the robot to reach. None of the 142 sites rated 0.8 or higher on day 1 could be reached with the 23 cm swab. Most were on the overhead shackle line, 1.3-2.3 m above the floor, or under equipment. On day 2 the robot reached a low shackle by tilting the camera 45\textdegree{} upward from a nearby stop, and it reached inside the drum with a 20 cm stand-off. The planner did not propose either of these poses; the operator chose them. Reaching these sites routinely needs different hardware, and a longer swab tool, a lifting column or a telescoping end effector would make them reachable. The reachability analysis already reports which sites each change would make reachable, so the gain can be estimated before the hardware is built.

\subsection{Comparison with related studies}

Table 9 compares the results reported by the closest studies with this study. The numbers come from different tasks, data and settings, so they describe the conditions under which each system was tested and do not rank the systems. The two earlier robotic swabbing studies measured how well a fixed arm swabs or tests a known surface in the laboratory (Mahmoudi et al., 2025; Tian et al., 2026). Our study adds the steps that come before that swab in a processing plant, choosing the site and reaching it after the robot has driven there, and because the robot carries the same kind of sponge swab, its samples could enter the same recovery and assay procedures. The disinfection robots are the closest in how they choose surfaces (Hu et al., 2020; Oh et al., 2025; Qiu et al., 2022). Oh et al. (2025) chose the correct surface in 92.5\% of laboratory images with a fixed arm, and our VLM correction chose the intended surface in all 11 field scenes. Their targets, however, were hospital objects that only had to be irradiated from a distance, while the targets in this study had to be touched within a few centimeters in a plant that changed between visits.

\begin{table}[!htb]
\centering
\caption{Results reported by related studies and by this study.}
\label{tab:9}
\scriptsize
\setlength{\tabcolsep}{2.5pt}\renewcommand{\arraystretch}{0.92}
\begin{tabular}{>{\raggedright\arraybackslash}p{0.161\linewidth}>{\raggedright\arraybackslash}p{0.208\linewidth}>{\raggedright\arraybackslash}p{0.180\linewidth}>{\raggedright\arraybackslash}p{0.227\linewidth}>{\raggedright\arraybackslash}p{0.170\linewidth}}
\toprule
\textbf{Study} & \textbf{Platform and setting} & \textbf{Task} & \textbf{Reported result} & \textbf{Difference from this study} \\
\midrule
Mahmoudi et al. (2025) & Fixed UR5e arm; laboratory test pad & Force-controlled swabbing of a 10 \texttimes{} 10 cm pad & 98.4\% recovery of a 1 mL water spike and 99.5\% coverage, against 94.8\% recovery by trained technicians & Site fixed in advance; no mobility or site choice \\
Tian et al. (2026) & Fixed UR5e arm with extraction module and immunosensor; laboratory & Swabbing, extraction and detection of E. coli O157:H7 & Detection limit 10 CFU/mL; parts validated separately on inoculated samples & Site fixed in advance; no mobility \\
Lee et al. (2013) & Handheld 1.3 kg fluorescence imager & Imaging organic residue and biofilm on equipment & Residue shown to the inspector on a tablet (qualitative) & A person chooses where to point; no robot \\
Qin et al. (2011) & Line-scan hyperspectral imager with 400 nm LEDs; laboratory & Detecting chicken fat, blood and feces on stainless steel & All 120 samples separated from clean steel with a two-band ratio & Prepared samples; no robot \\
Mason et al. (2024), RoBUTCHER & Two industrial arms in a fixed cell; 94 labeled carcasses & Autonomous pork shoulder removal & 13 of 34 attempts fully autonomous (3 of the first 17, 10 of the last 17) & Cutting, not hygiene sampling \\
Hu et al. (2020) & Mobile manipulator with RTAB-Map octomap; about 22,500 training images & Segmenting high-touch areas for disinfection & Average precision 0.32 on pull surfaces such as handles & Trained segmenter; no contact \\
Qiu et al. (2022) & 3D reconstruction of scanned rooms; simulated disinfection & High-touch surface recognition & 53 Hz reconstruction; up to 20\% more surfaces disinfected in the same time & Simulation only; no contact \\
Oh et al. (2025) & Fixed UR10e with Grounded SAM and a VLM; laboratory & Zero-shot surface selection for UV disinfection & Correct surface in 92.5\% of 400 images of five hospital objects & Fixed arm; irradiation from a distance \\
Pierson et al. (2021) & Mobile UVC robot; food bank warehouse & Nightly autonomous disinfection & More than 50 patrols on a fixed route over a static map & No surface choice or contact \\
Yang et al. (2023), Set-of-Mark & GPT-4V on images & Referring-expression grounding & 86.4\% with marks against 25.7\% without (RefCOCOg) & Images only; no robot \\
Nasiriany et al. (2024), PIVOT & Mobile manipulator and Franka arm; office and laboratory & Iterative visual prompting for points and actions & Reaching a can rose from 50\% to 100\% with more rounds & Household objects; baseline in Table 5 \\
Liu, Fang, et al. (2024), MOKA & Fixed Franka; tabletop & Mark-based keypoint choice with GPT-4V & 74\% mean success on eight subtasks, against 61\% for VoxPoser & Tabletop; baseline in Table 5 \\
W. Huang et al. (2023), VoxPoser & Fixed arm and two fixed cameras; tabletop & Language-model-composed 3D value maps & 88\% success on five real tasks & Tabletop; baseline in Table 5 \\
W. Huang et al. (2024), ReKep & Fixed or hand-pushed Franka arms; tabletop & VLM-written keypoint constraints & 44.3\% success over seven tasks, against 10.0\% for VoxPoser & Tabletop; baseline in Table 5 \\
Kim et al. (2024), OpenVLA & Laboratory arms; 970,000 training episodes & Vision-language-action policy & 70.6\% success on 17 tabletop tasks & Needs demonstrations from similar scenes \\
Rosinol et al. (2020), Kimera & EuRoC sequences and a simulator & Metric-semantic mesh mapping & Semantic mIoU 80.1\% with ground-truth depth, 57.2\% with estimated depth & No robot task; static scenes \\
Maggio et al. (2024), Clio & Legged robot with arm; offices and a university building & Task-driven open-set scene graphs & 57\% of 21 grasp attempts & One session; static map \\
Liu, Orru, et al. (2024), OK-Robot & Mobile manipulator; 10 homes & Open-vocabulary pick and drop & 58.5\% of 171 trials & Map fixed after the first scan \\
Yan et al. (2024), DovSG & Mobile manipulator; rooms & Scene-graph update after objects move & 35\% long-horizon success, against 5\% for OK-Robot & Change detected from depth; homes and laboratories \\
This study & Husky and UR5e; pilot-scale poultry plant, two days, one map & VLM site choice, target correction and force-guarded contact & 8 of 12 attempts on the intended surface; intended surface in 11 of 11 scenes; target-to-contact distance from a median 168 mm (map) to 13 mm (corrected) & - \\
\bottomrule
\end{tabular}
\par\vspace{2pt}\noindent\begin{minipage}{\linewidth}\scriptsize Results are as reported in each paper. The studies used different tasks, data and success criteria, so the numbers show the setting of each system and are not directly comparable. Table 5 compares the VLM point-selection methods with Claude Opus 5.5 on the same field images.\end{minipage}
\end{table}

The VLM point-selection methods reached 44-88\% task success on tabletops in their own papers (W. Huang et al., 2023; W. Huang et al., 2024; Liu, Fang, et al., 2024). In our plant the same methods put 1 to 8 of 11 targets on the intended surface (Table 5), and their failures came from the open-vocabulary detectors and segmenters that supply the VLM input, not from the VLM itself. This agrees with the original papers, which trace most failures to perception. It also agrees with Yang et al. (2023), who showed that numbered marks on candidate regions raised the grounding accuracy of GPT-4V from 25.7\% to 86.4\%. The mapping systems in Table 9 reached 57-59\% task success in offices and homes with maps that stayed fixed after the first scan (Liu, Orru, et al., 2024; Maggio et al., 2024), and DovSG raised long-horizon success from 5\% to 35\% by updating its map after objects moved (Yan et al., 2024). Our robot did not update its map. It kept its targets accurate by correcting them in the live image at every stop, which remains possible when depth on wet steel is too poor to support a map update.

\FloatBarrier
\subsection{Limitations and future work}

The experimental evidence directly comes from a field deployment, with 12 swab attempts and 11 scenes, so the confidence intervals are wide, and only the differences from the two VoxPoser variants and from map-only targeting are statistically significant. An operator approved every arm motion as a safety measure for a first deployment beside processing equipment. This supervision is not a limit of the method, because the approval step can be replaced by an agent loop in which the VLM checks each planned step and its outcome before it calls the next one. Whether a point was on the intended surface was judged by the VLM, and the operator confirmed these judgments against the site-selection literature, agreeing on every point except one ReKep point (Section 4.1), but the operator saw the VLM judgments, so this is a confirmation and not a blinded independent annotation. The robot used a single RGB-D camera on the wrist of the arm. At each site the swab was pressed against the target, but no full 10 \texttimes{} 10 cm swabbing stroke was made and no microbiological assay was done. The study covers one plant and one robot, and it includes no learned VLA baseline.

The next version of the system will address these limits. First, the map will be improved by reconstructing the main equipment as complete 3D objects, so that targets can be planned on surfaces the mapping drive saw only in part, and the objects will be updated from the changes seen at each visit. Second, the robot will run with full autonomy, with the VLM closing the loop between navigation, targeting and verification, and a vision-language-action policy will be tested for the last few centimeters before contact. Third, several cameras will be mounted on the base and the arm, so that the robot sees targets and obstacles that the wrist camera misses. Fourth, the VLM will also mark areas the robot must not enter, such as open drain covers, as no-go zones in the map. Fifth, an open-weight VLM will be fine-tuned on plant images to replace the proprietary model. Finally, the robot will swab the full 10 \texttimes{} 10 cm area at each site, the samples will be assayed, and a further sensing modality, such as fluorescence imaging, will be tested to validate the chosen swab sites against measured contamination instead of expert judgment alone.

\section{Conclusions}

We deployed a mobile manipulator that maps a pilot-scale poultry processing plant, uses a vision-language model to label its surfaces and rate their hygiene risk without task-specific training, and swabs the selected surfaces after correcting each target in the live image. The field results support three conclusions. First, a 3D map is a useful prior for where to go and which surface to swab, but not for where to put the swab. On day 1 it deviated by 83-177 mm at every site, and on day 2 a machine stood about 2 m from its mapped position. Second, correcting the target with the VLM at the stop removes this error. Over paired spots, the target moved from a median 168 mm to 13 mm from the actual contact, and 8 of 12 attempts touched the intended surface without any task-specific training. Third, on the same field images, the VLM correction picked the intended surface more reliably than the published VLM point-selection methods, at the lowest compute per target, because it uses depth and robot geometry instead of open-vocabulary detectors.

\subsubsection*{Acknowledgments}

This work was supported by the project award no. 2023-70442-39232, from the U.S. Department of Agriculture's National Institute of Food and Agriculture. Any opinions, findings, conclusions, or recommendations expressed in this publication are those of the author(s) and should not be construed to represent any official USDA or U.S. Government determination or policy. We thank the staff of the University of Arkansas Pilot Processing Plant for access.

\subsubsection*{Conflict of interest statement}

The authors declare no conflict of interest.

\subsubsection*{Data availability statement}

The field data supporting this study are available from the corresponding author on reasonable request. They comprise the RTAB-Map database, mission logs, per-touch evaluation bundles (images, depth, camera poses, joint angles and contact positions) and the baseline outputs.

\subsubsection*{Author contributions}

\textbf{Chaitanya Pallerla}: Conceptualization, Data curation, Formal analysis, Investigation, Methodology, Validation, Visualization, Writing -- original draft. \textbf{Shiva Paudel}: Conceptualization, Data curation, Investigation, Writing -- review \& editing. \textbf{Dongyi Wang}: Funding acquisition, Resources, Supervision, Writing -- review \& editing.

\end{document}